\documentclass[10pt,journal,twoside]{IEEEtran}

\usepackage{cite}
\usepackage{hyperref}
\hypersetup{colorlinks=true,citecolor=blue}
\usepackage{amsmath,amssymb,amsfonts}
\usepackage{booktabs}
\usepackage{multirow}
\usepackage{tabularx}
\usepackage{array}
\usepackage{graphicx}
\usepackage[table]{xcolor}
\usepackage{colortbl}
\usepackage{algorithm}
\usepackage{algorithmic}
\usepackage{microtype}
\usepackage{url}
\definecolor{memoshade}{HTML}{EAF2FB}
\newcolumntype{C}{>{\centering\arraybackslash}X}
\newcolumntype{R}{>{\raggedleft\arraybackslash}X}
\newcolumntype{L}{>{\raggedright\arraybackslash}X}
\AtBeginDocument{%
  \setlength{\abovedisplayskip}{5pt plus 2pt minus 1.5pt}%
  \setlength{\belowdisplayskip}{5pt plus 2pt minus 1.5pt}%
  \setlength{\abovedisplayshortskip}{3pt plus 1.5pt minus 1pt}%
  \setlength{\belowdisplayshortskip}{3pt plus 1.5pt minus 1pt}%
}

\hypersetup{
  pdftitle={MemoFlow: Memory-Anchored Flow Matching for Coupled Trajectory Imputation and Forecasting},
  pdfauthor={Jiayang Wu, Yonghao Wu, Jiahao Zhang, Haitao Yuan, Wensheng Gan, and Philip S. Yu},
  pdfkeywords={trajectory forecasting, missing observations, trajectory memory retrieval, conditional flow matching, coupled generation}
}

\begin{document}

\title{MemoFlow: Memory-Anchored Flow Matching for Coupled Trajectory Imputation and Forecasting}

\author{Jiayang~Wu$^{*}$, Yonghao~Wu$^{*}$, Jiahao~Zhang, Haitao~Yuan, \\ Wensheng~Gan$^{\dag}$, and~Philip~S.~Yu,~\IEEEmembership{Life~Fellow,~IEEE}

\thanks{This work was supported in part by the National Natural Science Foundation of China under Grant 62272196 and the Guangzhou Basic and Applied Basic Research Foundation under Grant 2024A04J9971.}

\thanks{Jiayang Wu is with the School of Engineering, Westlake University, Hangzhou 310030, China (e-mail: csjywu1@gmail.com).}
\thanks{Yonghao Wu and Jiahao Zhang are with the School of Computer Science, South China Normal University, Guangzhou 510631, China (e-mail: yonghaowu369@gmail.com, jerrycu@m.scnu.edu.cn).}
\thanks{Haitao Yuan is with the College of Computing and Data Science, Nanyang Technological University, Singapore 639798 (e-mail: haitao.yuan@ntu.edu.sg).}
\thanks{Wensheng Gan is with the College of Cyber Security, Jinan University, Guangzhou 510632, China (e-mail: wsgan001@gmail.com).}
\thanks{Philip S. Yu is with the Department of Computer Science, University of Illinois Chicago, Chicago, IL 60607, USA (e-mail: psyu@uic.edu).}

\thanks{$^{*}$Jiayang Wu and Yonghao Wu contributed equally to this work. $^{\dag}$Corresponding author: Wensheng Gan}
}

\markboth{IEEE Transactions on Knowledge and Data Engineering}%
{Wu \MakeLowercase{\textit{et al.}}: MemoFlow: Memory-Anchored Flow Matching for Coupled Trajectory Imputation and Forecasting}

\maketitle

\begin{abstract}
Real-world trajectory forecasting in autonomous driving, urban analytics, and mobile robotics rarely relies on pristine observations. Occlusions, detector dropouts, tracking identity switches, and packet loss routinely interrupt historical motion sequences, hiding critical changes in velocity, heading, and intention. Crucially, missing-history uncertainty and future-motion uncertainty are structurally coupled: distinct plausible completions of an unobserved past imply different kinematic states and give rise to different distributions of future motion. Existing paradigms break this coupling. Two-stage impute-then-forecast pipelines and mask-conditioned predictors collapse historical ambiguity into a single recovered trajectory or latent context, forcing all downstream hypotheses to inherit the same potentially erroneous motion state. In addition, standard generative flows transport unstructured Gaussian noise across an ambiguous temporal gap, whereas memory-based predictors suffer from geometric boundary mismatches or neighbor aggregation that blurs distinct modes. To overcome these structural limitations, we propose \textbf{MemoFlow}, a memory-anchored conditional flow matching framework that unifies historical imputation and future forecasting within a single mode-preserving transport process. MemoFlow replaces blind Gaussian priors with a structured multimodal source distribution and two tightly coupled stages: Trajectory Memory Retrieval (TMR) uses distinct, smoothly observation-aligned complete motion modes via mask-aware kinematic keys and relevance-aware endpoint coverage, while Conditional Flow Adaptation (CFA) performs within-mode variational residual refinement and observation-preserving continuous flow transport to produce matched completion-forecast pairs. On Argoverse~2 and all five ETH/UCY scenes, MemoFlow establishes consistent state-of-the-art accuracy over general, incomplete-history, and generative baselines across missing patterns, missing ratios, and heterogeneous road users. Under 50\% mixed missingness on Argoverse~2, MemoFlow lowers future minADE by 30.1\%, minFDE by 28.4\%, and missing-history reconstruction error by 32.1\% relative to MoFlow, while operating at 1.13~ms per query (885~Hz) with 35.2\% fewer parameters than Trajectron++.
\end{abstract}


\IEEEpeerreviewmaketitle

\section{Introduction}
\label{sec:introduction}

Predicting the future motion of dynamic traffic participants from spatiotemporal observation logs is a foundational capability in autonomous driving, intelligent transportation systems, robot navigation, and human-aware urban planning~\cite{korbmacher2022review,chen2026trajectorysurvey}. When complete and noise-free observation windows are available, modern deep predictors capture rich multimodal future trajectories through equivariant reasoning~\cite{xu2023eqmotion}, spatiotemporal graphs~\cite{guo2022astgnn}, Transformers~\cite{shi2023trajectory}, and continuous generative flows~\cite{fu2025moflow}. In operational deployments, however, observed trajectories are frequently fragmented by physical occlusions, perception blind spots, tracking identity switches, and wireless telemetry drops. Missing historical intervals often span critical maneuvers such as braking, turning, or lane changes that govern an agent's instantaneous velocity, heading, and underlying route intention.

\begin{figure}[!t]
  \centering
  \includegraphics[width=\columnwidth]{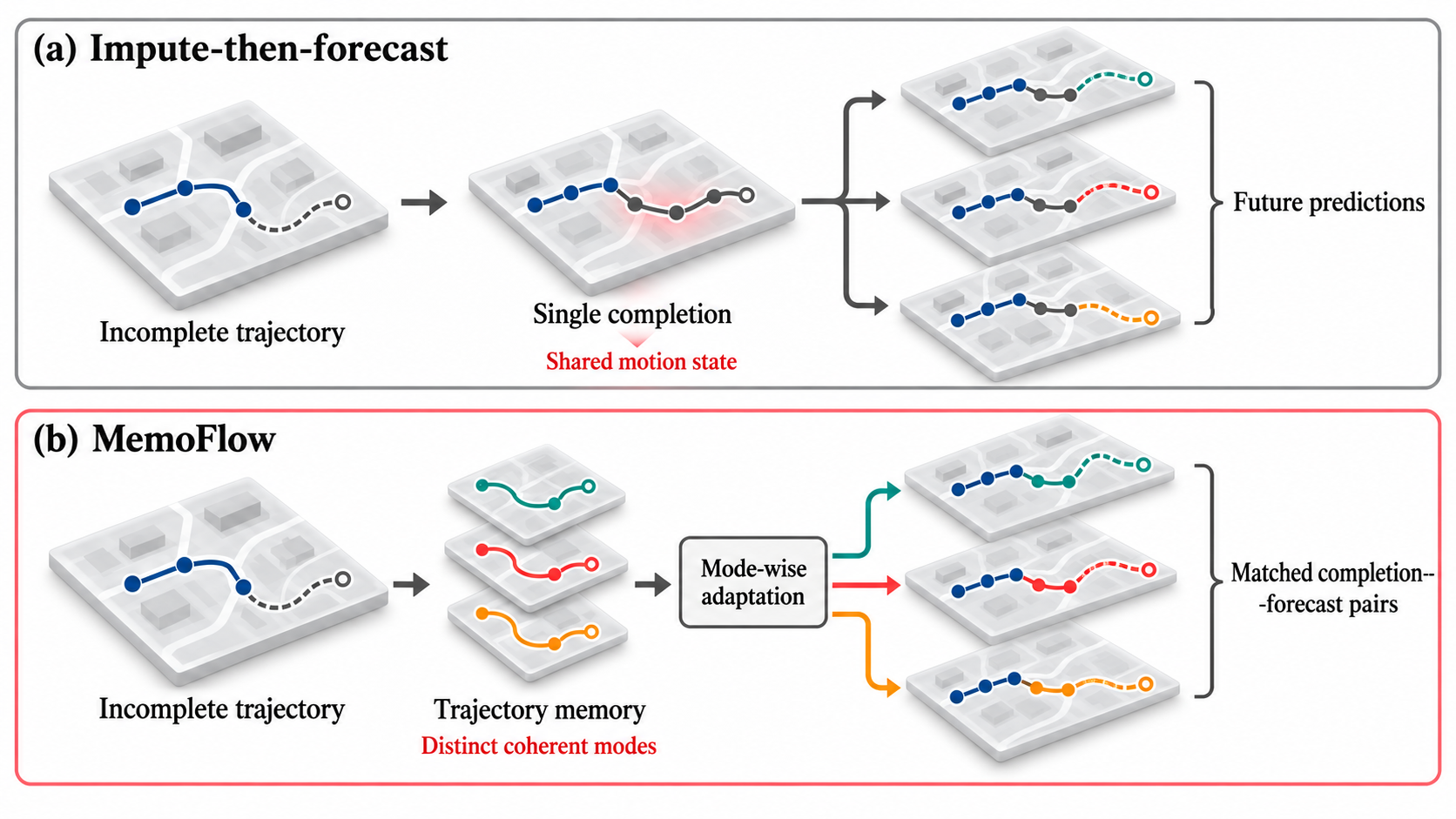}
  \caption{Paradigm comparison under incomplete observations. (a) Conventional impute-then-forecast methods collapse historical ambiguity into a single completion, forcing every future hypothesis to share the same motion state. (b) MemoFlow retrieves distinct coherent motion modes and performs mode-wise conditional flow adaptation to generate matched history-completion and future-forecast pairs.}
  \label{fig:memoflow-overview}
\end{figure}

The central scientific challenge of incomplete-history forecasting goes beyond interpolating missing coordinates, because \emph{historical uncertainty and future uncertainty are structurally coupled}. When recent or intermediate observations are missing, multiple kinematically plausible paths can bridge the visible points. Each candidate historical interpretation implies a distinct kinematic state at the forecast origin and therefore induces a different conditional distribution over future routes.

Existing literature tackles incomplete observations through two dominant paradigms: directly encoding visible coordinates alongside binary missingness masks~\cite{becker2021missformer,liao2024physics} or reconstructing the missing history first and feeding the completed trace into a downstream forecaster~\cite{qin2023mpe,chib2024mstip,chib2024pedestrian}. Both paradigms, together with recent retrieval-augmented and generative motion models, suffer from two structural bottlenecks that fundamentally limit prediction accuracy under severe missingness.

\textbf{Bottleneck 1: Premature modal collapse of historical ambiguity.} As depicted in Fig.~\ref{fig:memoflow-overview}(a), reducing an ambiguous missing segment to one point estimate or one deterministic context embedding forces every downstream future branch to originate from a single inferred motion state. Whenever the unobserved interval hides a maneuver transition, any imputation bias propagates directly into the entire forecast distribution while alternative history-future correspondences are permanently discarded. Similarly, recent diffusion and flow matching predictors~\cite{bae2024singulartrajectory,fu2025moflow,xing2025goalflow} sample future diversity from an unstructured isotropic Gaussian prior conditioned only on a single masked encoder state. Asking one neural vector field to simultaneously invent diverse global maneuvers from Gaussian noise and resolve missing-history ambiguity entangles distinct motion modes inside a shared latent space.

\textbf{Bottleneck 2: The query-mismatch versus mode-blurring dilemma in trajectory memory.} Non-parametric trajectory memories~\cite{marchetti2020mantra_tpami,xu2022memonet,ding2024realgen} offer an attractive structural remedy because each stored trajectory encodes a concrete, empirically valid history-future motion mode. Under incomplete observations, however, conventional retrieval breaks down in two ways. First, raw trajectory similarity ignores the observation mask, confusing distinct visibility patterns that happen to yield similar linear interpolations~\cite{wang2025missingpatterns}. Second, an unmodified historical exemplar rarely intersects the query's visible coordinates exactly. Reusing retrieved trajectories verbatim introduces hard geometric discontinuities at observed timestamps, whereas pooling or averaging multiple neighbors smears out the turns and destination branches that distinguish coherent modes.

To address both bottlenecks, we propose \textbf{MemoFlow}, a memory-anchored conditional flow matching framework for coupled trajectory imputation and forecasting. Rather than treating imputation as preprocessing or transporting blind Gaussian noise across an uncertain temporal boundary, MemoFlow models the complete past-and-future trajectory directly as a single state in $\mathbb{R}^{(T_h+T_f)\times 2}$ and decomposes generation into \emph{structured multimodal source construction} and \emph{mode-preserving continuous transport}. Specifically, Trajectory Memory Retrieval (TMR) queries a training-set trajectory memory using a mask-aware kinematic descriptor, smoothly warps each of the top-$K$ exemplars to match the visible observations via fast banded least-squares alignment, and selects $S$ geometrically distinct anchors via relevance-aware endpoint coverage. Conditional Flow Adaptation (CFA) then refines each selected anchor independently: a lightweight variational motion-mode adapter absorbs local within-mode speed and curvature residuals, and an observation-preserving conditional flow integrates each anchored source along straight ordinary differential equation (ODE) paths while enforcing exact hard projection onto visible historical coordinates. Because every generated sample remains anchored to its own retrieved reference throughout integration, MemoFlow generates $S$ strictly paired history completions and future forecasts without cross-mode collapse or neighbor-averaging blur, as illustrated in Fig.~\ref{fig:memoflow-overview}(b).

Extensive experiments across Argoverse~2 (AV2)~\cite{wilson2021argoverse} and all five ETH/UCY pedestrian benchmarks~\cite{pellegrini2009eth,lerner2007ucy} verify that this unified design delivers decisive gains in both accuracy and efficiency. Under 50\% mixed missingness on AV2, MemoFlow lowers minADE by 30.1\%, minFDE by 28.4\%, meanADE by 20.2\%, miss rate by 39.8\%, and missing-history reconstruction error by 32.1\% relative to MoFlow~\cite{fu2025moflow}, while cutting cross-conditioned mismatch (HistADE@F) by 38.2\%. Crucially, the entire TMR--CFA pipeline executes in 1.13~ms per query (885~Hz) on a single RTX~4090 GPU with 0.92M parameters, running 42.3\% faster with 35.2\% fewer parameters than Trajectron++~\cite{salzmann2020trajectron}.

The primary contributions of this work are fourfold:
\begin{itemize}
  \item \textbf{Coupled joint formulation:} We reframe incomplete-history trajectory forecasting as mode-anchored joint generation over the unified history-future space, explicitly preserving the one-to-one correspondence between plausible historical interpretations and compatible future distributions.
  \item \textbf{Unified memory-anchored flow architecture:} MemoFlow couples mask-aware Trajectory Memory Retrieval (TMR) with observation-preserving Conditional Flow Adaptation (CFA). It uses smoothly aligned empirical motion anchors as flow priors and refines them through staged variational-flow optimization.
  \item \textbf{Exact boundary consistency and real-time complexity:} We derive an efficient banded smooth alignment, hard observation-projection ODE integration, and complete asymptotic complexity bounds, showing that exact memory search contributes only 4.5\% of end-to-end latency and enables 885~Hz real-time inference.
  \item \textbf{Comprehensive empirical verification:} Through multi-benchmark evaluations across vehicle and pedestrian domains, cross-conditioned consistency diagnostics, component ablations, missingness-regime stress tests, and Pareto efficiency profiling, we demonstrate how TMR and CFA synergistically resolve coupled spatiotemporal uncertainty.
\end{itemize}

\section{Related Work}  \label{sec:related}

To position MemoFlow within recent advances in spatiotemporal data mining and generative motion modeling, we examine three closely related research lines: trajectory forecasting under incomplete histories, retrieval-augmented motion modeling, and conditional flow matching. We conclude by distilling the specific structural research gap addressed by our framework.

\subsection{Trajectory Forecasting Under Incomplete Observations}

Multimodal trajectory forecasting from complete observation windows has progressed rapidly via social pooling and spatiotemporal graphs~\cite{gupta2018socialgan,mohamed2020social}, dynamic interaction encoders~\cite{salzmann2020trajectron}, equivariant motion reasoning~\cite{xu2023eqmotion}, and Transformer-based architectures~\cite{shi2023trajectory,zhou2023querycentric}. Parallel data-mining research on urban spatiotemporal series further models dynamic graph heterogeneity~\cite{guo2022astgnn}, predictable latent factors~\cite{hou2024latentfactors}, and neural differential dynamics~\cite{han2025agcnde}. Yet the vast majority of these predictors assume unbroken observation histories and degrade sharply once coordinates disappear.

Dedicated studies on incomplete-history forecasting follow two tracks. The first track embeds missingness directly into the encoder or suppresses corrupted frames. MissFormer introduces (in-)attention masking to filter missing observations within a Transformer encoder~\cite{becker2021missformer}, OOSTraj denoises vision-positioning artifacts for temporarily out-of-sight agents~\cite{zhang2024oostraj}, and MomAD leverages historical momentum queues to stabilize planning against single-frame occlusions~\cite{song2025momad}. The second track explicitly reconstructs unobserved positions before or alongside prediction. TrajImpute systematically benchmarks imputation-plus-forecasting pipelines across missing ratios and mask patterns~\cite{chib2024pedestrian}. MS-TIP introduces an imputation-aware temporal representation for pedestrian prediction~\cite{chib2024mstip}, MPE applies multi-level point embeddings to share features across imputation and forecasting~\cite{qin2023mpe}, MM-STGED recovers map-constrained trajectories through micro-macro spatiotemporal graphs~\cite{wei2024mmstged}, and physics-informed models regularize missing-observation forecasting with vehicle kinematics~\cite{liao2024physics}. In addition, broader data-synthesis studies demonstrate that missingness masks themselves encode informative structural signals that should be modeled explicitly rather than erased during preprocessing~\cite{wang2025missingpatterns}. Even when reconstruction and forecasting share a backbone, existing methods still optimize them via separate heads or condition all future branches on a single imputed state, severing mode-level coupling between missing pasts and multimodal futures.

\subsection{Retrieval-Augmented and Memory-Based Motion Modeling}

External trajectory memories supply concrete empirical motion patterns that parametric latent bottlenecks struggle to separate. MANTRA stores past-future trajectory pairs in a trainable external memory and combines retrieved futures with iterative writing controllers~\cite{marchetti2020mantra_tpami}. MemoNet decouples past-motion and destination-intention memories using a learned retrospective similarity metric~\cite{xu2022memonet}. Beyond single-agent forecasting, RealGen retrieves and composes traffic behaviors for controllable scenario synthesis~\cite{ding2024realgen}, STORM learns road-network trajectory similarity by exploiting spatiotemporal continuity~\cite{li2026storm}, and retrieval-augmented time-series forecasters inject analogous historical segments as external inductive biases~\cite{tire2026retrieval}. Deploying memory retrieval under incomplete histories introduces unique algorithmic tensions. Missing points strip instantaneous velocity and heading cues required for reliable nearest-neighbor ranking, while raw retrieved exemplars exhibit boundary offsets against visible query coordinates. Directly substituting a retrieved candidate violates observed positions, whereas weighted averaging across neighbors collapses distinct route branches into dynamically infeasible middle paths. At the systems layer, similarity search can be executed exactly or accelerated via inverted-file product quantization (IVF-PQ), hierarchical navigable small-world (HNSW) graphs, or GPU-accelerated indexing~\cite{jegou2011product,malkov2020efficient,johnson2021billion}. Understanding the exact trade-off between top-$K$ retrieval fidelity and end-to-end latency is therefore critical when deploying memory-backed predictors at real-time control frequencies.

\subsection{Generative Flow Matching for Spatiotemporal Trajectories}

Generative models have emerged as the premier paradigm for representing complex multimodal trajectory distributions. Early variational frameworks learn conditional latent distributions over future motion~\cite{kingma2014auto,sohn2015cvae,salzmann2020trajectron}, while denoising diffusion models such as MID~\cite{gu2022mid}, LED~\cite{mao2023led}, SingularTrajectory~\cite{bae2024singulartrajectory}, and Diff-RNTraj~\cite{wei2024diffrntraj} progressively refine noisy paths into diverse trajectories. Because iterative diffusion sampling incurs high computational overhead, simulation-free flow matching~\cite{lipman2023flow}, rectified flow~\cite{liu2023rectified}, and minibatch optimal-transport conditional flow matching (OT-CFM)~\cite{tong2024improving} learn straight continuous velocity fields that map arbitrary source distributions to target distributions in far fewer ODE steps.

Recent top-tier studies have adapted flow matching to sequential and motion domains. Trajectory Flow Matching (TFM) trains simulation-free continuous-time dynamics for irregularly sampled clinical time series~\cite{zhang2024tfm}. MoFlow achieves fast human trajectory forecasting by distilling conditional flow matching via implicit maximum likelihood estimation~\cite{fu2025moflow}. GoalFlow couples goal-point conditioning with flow matching to stabilize multimodal autonomous driving trajectories~\cite{xing2025goalflow}. Despite rapid progress, existing flow-based trajectory predictors still initiate transport from isotropic Gaussian noise (or goal-conditioned Gaussian perturbations) and supply incomplete observations solely as a conditioning vector, leaving the structural dependency between missing-history recovery and future trajectory branching implicit and vulnerable to collapse.

\subsection{Summary and Research Gap}

Synthesizing the three research threads reveals a clear structural gap. First, incomplete-history forecasters~\cite{becker2021missformer,chib2024mstip,chib2024pedestrian} resolve missingness via single completions or masked embeddings, causing premature modal collapse across coupled history-future hypotheses. Second, memory-based predictors~\cite{marchetti2020mantra_tpami,xu2022memonet,ding2024realgen} retain concrete multi-branch exemplars, yet lack mask-aware retrieval and continuous geometry-preserving adaptation under partial observations. Third, recent flow matching predictors~\cite{fu2025moflow,xing2025goalflow,zhang2024tfm} offer fast continuous transport but start from unstructured Gaussian priors that ignore empirical past-future motion modes and do not jointly enforce hard observation boundaries over missing histories. MemoFlow bridges all three lines directly by constructing a smoothly aligned, mode-separated empirical prior via TMR and executing observation-preserving joint history-future transport via CFA.

\section{Methodology}  \label{sec:method}

\begin{figure*}[!t]
  \centering
  \includegraphics[width=\textwidth]{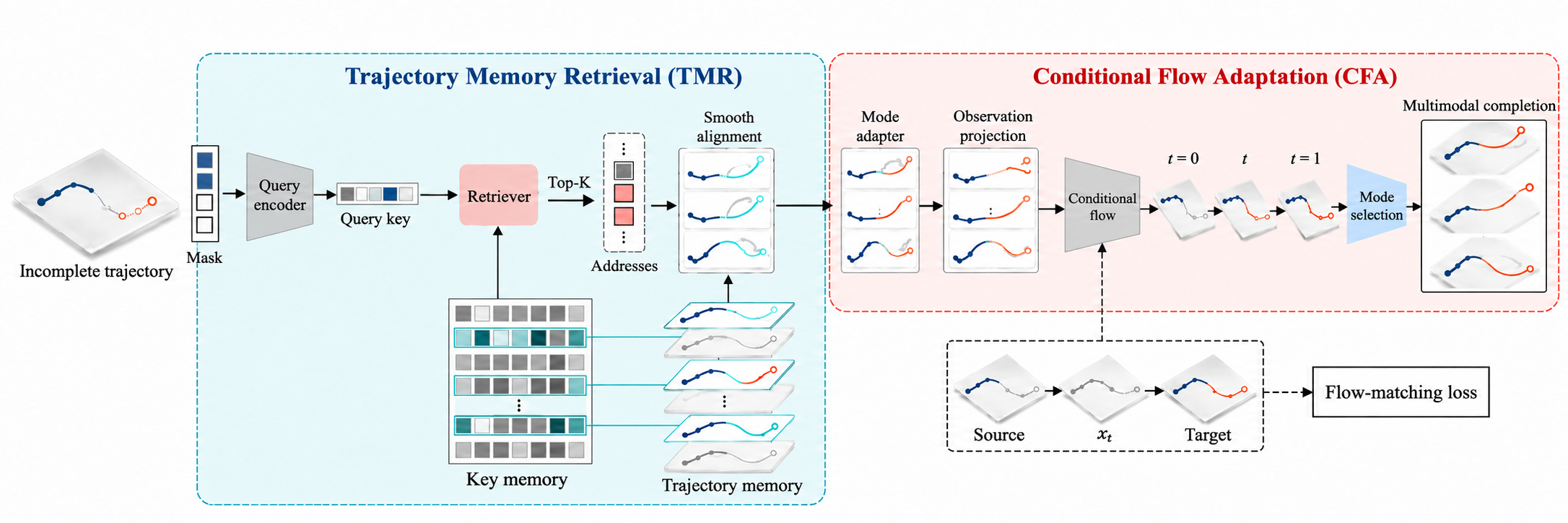}
  \caption{Overall architecture of MemoFlow. Trajectory Memory Retrieval (TMR) encodes the incomplete query and mask into a canonical kinematic key, retrieves top-$K$ complete trajectories, and smoothly aligns them to fit visible coordinates. Conditional Flow Adaptation (CFA) refines the aligned modes via a variational mode adapter, hard observation projection $\mathcal{P}_q$, and conditional flow integration $\mathcal{V}_\Theta$ to output matched completion—forecast pairs. The lower path illustrates conditional flow-matching training.}
  \label{fig:memoflow-framework}
\end{figure*}

Building on the structural insight identified above, we now present \textbf{MemoFlow}, a unified framework that couples non-parametric trajectory memory with continuous conditional flow matching. Given an incomplete historical trajectory and its binary observation mask, MemoFlow operates in two cohesive stages as illustrated in Fig.~\ref{fig:memoflow-framework}. First, \textbf{Trajectory Memory Retrieval (TMR)} constructs a structured multimodal source set by retrieving mask-compatible complete trajectories from the training memory, smoothly warping them to match the visible coordinates, and selecting $S$ diverse anchors. Second, \textbf{Conditional Flow Adaptation (CFA)} transforms each anchor independently through a variational motion-mode adapter and an observation-preserving conditional flow field to produce $S$ matched history-completion and future-forecast pairs. We first formalize the coupled problem and canonical coordinate space, then detail TMR, CFA, staged optimization, inference, and computational complexity.

\subsection{Problem Formulation and Canonical Representation}
\label{sec:formulation}

For a query agent $q$, let $\mathbf{X}_q$ = $(\mathbf{X}_{q,1}$, $\ldots$, $\mathbf{X}_{q,T_h})$ $\in \mathbb{R}^{T_h \times 2}$ denote its ground-truth historical trajectory over $T_h$ past timestamps and $\mathbf{Y}_q$ = ($\mathbf{Y}_{q,1}$, $\ldots$, $\mathbf{Y}_{q,T_f})$ $\in \mathbb{R}^{T_f \times 2}$ denote its future trajectory over $T_f$ future timestamps, with total horizon $L$ = $T_h$ + $T_f$. Partial observability is specified by a binary mask $\mathbf{M}_q \in \{0, 1\}^{T_h}$, where $\mathbf{M}_{q,j}$ = 1 indicates that coordinate $\mathbf{X}_{q,j}$ is observed and $\mathbf{M}_{q,j}$ = 0 indicates a missing entry. The observed input sequence is defined as
\begin{equation}
  \mathbf{X}^{\mathrm{obs}}_q = \mathbf{M}_q \odot \mathbf{X}_q,
  \label{eq:observed_history}
\end{equation}
where $\odot$ denotes element-wise broadcasting along the spatial coordinates, zero-filling missing positions while supplying $\mathbf{M}_q$ explicitly to disambiguate unobserved entries from origin coordinates.

To preserve exact correspondence between alternative historical interpretations and their compatible futures, MemoFlow models the complete past-and-future trajectory jointly as a unified target state:
\begin{equation}
  \mathbf{U}^{1}_{q} = [\mathbf{X}_q, \mathbf{Y}_q] \in \mathbb{R}^{L \times 2}.
  \label{eq:joint_target}
\end{equation}
Within $\mathbf{U}^{1}_{q}$, the unobserved historical positions and all future positions constitute the free variables to be generated jointly, whereas the visible historical positions act as hard boundary constraints. Let $\bar{\mathbf{M}}_q$ = [$\mathbf{M}_q$, $\mathbf{0}_{T_f}$] $\in \{0,1\}^{L}$ extend the observation mask with zeros over the future window. We define the hard observation-projection operator $\mathcal{P}_q$: $\mathbb{R}^{L \times 2} \to \mathbb{R}^{L \times 2}$ coordinate-wise at every timestamp $j \in \{1, \ldots, L\}$ as
\begin{equation}
  [\mathcal{P}_{q}(\mathbf{U})]_{j} =
  \begin{cases}
    \mathbf{X}_{q,j}, & \text{if } j \le T_h \text{ and } \mathbf{M}_{q,j} = 1,\\
    \mathbf{U}_{j},   & \text{otherwise}.
  \end{cases}
  \label{eq:projection}
\end{equation}
Applying $\mathcal{P}_q$ guarantees that observed coordinates remain strictly invariant throughout source construction and continuous flow integration, eliminating observation drift.

\textbf{Heading-aligned canonicalization.} To ensure translation and rotation invariance across road geometries and camera frames, each query trajectory is canonicalized by placing its origin at the last visible historical position and rotating the trajectory into the local heading frame defined by the displacement vector between the last two visible positions (falling back to the identity rotation if fewer than two points are visible). All memory indexing, smooth alignment, and flow transport operate in this canonical frame $\mathbb{R}^{L \times 2}$, and final predictions are mapped back to global metric coordinates using the inverse rigid transform before evaluation.

\subsection{Trajectory Memory Retrieval (TMR)}
\label{sec:tmr}

Standard conditional flow models initialize ODE transport from isotropic Gaussian noise, forcing the vector field to synthesize global route topologies from scratch under missing-history uncertainty. TMR resolves this bottleneck by constructing a non-parametric, observation-aligned set of concrete motion anchors directly from complete training trajectories.

\textbf{Mask-aware kinematic retrieval.} We construct an external memory bank from complete trajectories in the training split $\mathcal{I}_{\mathrm{tr}}$:
\begin{equation}
  \mathcal{M} = \{(\mathbf{K}_{i}, \mathbf{V}_{i}) : i \in \mathcal{I}_{\mathrm{tr}}\}, \qquad \mathbf{V}_{i} = [\mathbf{X}^{\mathrm{full}}_{i}, \mathbf{Y}_{i}],
  \label{eq:memory}
\end{equation}
where $\mathbf{K}_i \in \mathbb{R}^{D_{\mathbf{K}}}$ is a normalized retrieval key and $\mathbf{V}_i \in \mathbb{R}^{L \times 2}$ is a complete canonicalized trajectory value. Validation and test queries access this fixed training-split memory without modification. During training, leave-one-out masking excludes a query's own index $i = q$ from its candidate set to prevent trivial identity memorization.

To ensure retrieval reflects both observed kinematics and visibility structure, we define a deterministic kinematic descriptor $\Phi_{\mathrm{kin}}(\mathbf{X}^{\mathrm{obs}}_q, \mathbf{M}_q)$ concatenating the linearly interpolated visible path, the binary mask $\mathbf{M}_q$, first- and second-order finite-difference motion summaries, and scalar speed statistics in the canonical frame. Passing this descriptor through $\ell_2$ normalization produces the query key:
\begin{equation}
  \mathbf{K}_{q} = \operatorname{Norm}\!\big(\Phi_{\mathrm{kin}}(\mathbf{X}^{\mathrm{obs}}_{q}, \mathbf{M}_{q})\big),
  \label{eq:key}
\end{equation}
with memory keys $\mathbf{K}_i$ computed identically using their observed masks. Embedding $\mathbf{M}_q$ directly inside $\Phi_{\mathrm{kin}}$ distinguishes identical interpolated shapes that arise from different missingness patterns (e.g., dense points versus a large gap), preserving retrieval fidelity across heterogeneous masks. Candidate similarity scores, the top-$K$ neighborhood $\mathcal{N}_q$, and temperature-scaled relevance weights are then computed by inner-product search:
\begin{equation}
\begin{aligned}
  S_{q,i} &= \mathbf{K}_{q}^{\top}\mathbf{K}_{i}, \qquad \mathcal{N}_{q} = \operatorname{TopK}_{i \in \mathcal{I}_{\mathrm{tr}}} S_{q,i}, \\
  W_{q,i} &= \frac{\exp(S_{q,i}/\tau_r)}{\sum_{m \in \mathcal{N}_{q}} \exp(S_{q,m}/\tau_r)},
\end{aligned}
  \label{eq:retrieval_scores}
\end{equation}
where $\tau_r > 0$ controls retrieval sharpness. Crucially, retrieved candidates are never averaged together: each entry remains an independent motion hypothesis.

\textbf{Banded smooth observation alignment.} Even a highly relevant memory trajectory $\mathbf{V}_i$ rarely passes exactly through the query's observed points. Hard-overwriting its visible indices introduces sharp velocity kinks at observation boundaries. Instead, TMR smoothly deforms every retrieved candidate $i \in \mathcal{N}_q$ by solving for an optimal displacement field $\boldsymbol{\delta}_{q,i}^{\star} \in \mathbb{R}^{L \times 2}$:
\begin{equation}
\begin{aligned}
  \boldsymbol{\delta}_{q,i}^{\star} = \arg\min_{\boldsymbol{\delta} \in \mathbb{R}^{L \times 2}}
  &\sum_{j=1}^{T_h} \mathbf{M}_{q,j} \left\| \mathbf{V}_{i,j} + \boldsymbol{\delta}_{j} - \mathbf{X}^{\mathrm{obs}}_{q,j} \right\|_2^2 \\
  &+ \lambda_{\mathrm{sm}} \sum_{j=2}^{L-1} \left\| \boldsymbol{\delta}_{j+1} - 2\boldsymbol{\delta}_{j} + \boldsymbol{\delta}_{j-1} \right\|_2^2 \\
  &+ \lambda_{\mathrm{ext}} \sum_{j=T_h+1}^{L} \left\| \boldsymbol{\delta}_{j} - \boldsymbol{\delta}_{j-1} \right\|_2^2.
\end{aligned}
  \label{eq:smooth-warp}
\end{equation}
The fidelity term pulls the candidate toward visible query points, the second-order difference penalty ($\lambda_{\mathrm{sm}} > 0$) preserves temporal smoothness across missing gaps, and the first-order future penalty ($\lambda_{\mathrm{ext}} > 0$) prevents unbounded linear extrapolation drift beyond $T_h$. Because Eq.~\eqref{eq:smooth-warp} decouples across spatial axes into two identical symmetric positive-definite pentadiagonal linear systems of size $L \times L$, it admits a closed-form $\mathcal{O}(L)$ banded solve per candidate, yielding the observation-aligned trajectory anchor:
\begin{equation}
  \widetilde{\mathbf{V}}_{q,i} = \mathbf{V}_{i} + \boldsymbol{\delta}_{q,i}^{\star}.
  \label{eq:warped-memory}
\end{equation}

\textbf{Training-time optimal-transport coupling.} Because identical observed histories can lead to multiple valid futures, pairing a training target with a mismatched retrieved mode forces the flow field to learn crossing, high-curvature paths~\cite{tong2024improving}. During training, we assign each query $q$ to a mode-compatible anchor in $\mathcal{N}_q$ using an endpoint-aware transport cost:
\begin{equation}
\begin{aligned}
  c_{q,i} &= (1 - \rho)\frac{1}{T_f}\sum_{t=1}^{T_f} \left\| \widetilde{\mathbf{V}}_{q,i,T_h+t} - \mathbf{Y}_{q,t} \right\|_{2} \\
  &\quad + \rho \left\| \widetilde{\mathbf{V}}_{q,i,L} - \mathbf{Y}_{q,T_f} \right\|_{2}, \qquad i \in \mathcal{N}_{q},
\end{aligned}
  \label{eq:coupling-cost}
\end{equation}
where $\rho \in [0,1]$ balances full-horizon path alignment and destination agreement. Sampling the training anchor index $I_q$ from the Gibbs coupling distribution
\begin{equation}
  \Pi_{q,i} = \frac{\exp(-c_{q,i}/\tau_{\mathrm{ot}})}{\sum_{m \in \mathcal{N}_{q}} \exp(-c_{q,m}/\tau_{\mathrm{ot}})}, \qquad I_q \sim \Pi_{q,\cdot},
  \label{eq:coupling_distribution}
\end{equation}
with temperature $\tau_{\mathrm{ot}} > 0$ produces short, non-crossing source--target couplings strictly confined to training. At test time, anchors are chosen solely from visible observations and retrieved endpoints via relevance-aware coverage (detailed in Section~\ref{sec:train-infer}).

\subsection{Conditional Flow Adaptation (CFA)}
\label{sec:cfa}

Given an observation-aligned reference anchor $\mathbf{R}_{q} = \widetilde{\mathbf{V}}_{q,I_q}$ supplied by TMR, trajectories within the same macroscopic route mode still exhibit query-specific variations in acceleration, turn radius, and exact stopping point. CFA accounts for these fine-grained within-mode variations through two coordinated mechanisms. A conditional variational adapter that shapes a query-specific source distribution around $\mathbf{R}_q$ and an observation-preserving conditional flow jointly transport the coordinates of the missing history and future.

\textbf{Variational motion-mode adapter.} Let $\mathbf{C}_q = (\mathbf{X}^{\mathrm{obs}}_q, \mathbf{M}_q, \mathbf{R}_q)$ aggregate the observable condition and assigned mode reference. Following the conditional variational autoencoder (CVAE) formalism~\cite{kingma2014auto,sohn2015cvae}, we introduce a compact latent variable $\mathbf{Z}_q \in \mathbb{R}^{d_z}$ governed by a training-time recognition posterior $q_{\Phi}$ and an inference-time conditional prior $p_{\Psi}$:
\begin{equation}
\begin{aligned}
  q_{\Phi}(\mathbf{Z}_q \mid \mathbf{U}^{1}_{q}, \mathbf{C}_q) &= \mathcal{N}\!\left(\boldsymbol{\mu}^{\mathrm{post}}_q, \operatorname{diag}\!\left[(\boldsymbol{\sigma}^{\mathrm{post}}_q)^2\right]\right), \\
  p_{\Psi}(\mathbf{Z}_q \mid \mathbf{C}_q) &= \mathcal{N}\!\left(\boldsymbol{\mu}^{\mathrm{prior}}_q, \operatorname{diag}\!\left[(\boldsymbol{\sigma}^{\mathrm{prior}}_q)^2\right]\right),
\end{aligned}
  \label{eq:variational-distributions}
\end{equation}
parameterized by lightweight pooled temporal multilayer perceptron (MLP) encoders of width $D_{\mathrm{var}}$. A shared residual decoder $\mathcal{G}_{\eta}$ maps both a posterior sample $\mathbf{Z}^{\mathrm{post}}_q \sim q_{\Phi}$ and the prior mean $\boldsymbol{\mu}^{\mathrm{prior}}_q$ into masked coordinate residuals:
\begin{equation}
\begin{aligned}
  \boldsymbol{\Delta}^{\mathrm{post}}_{q} &= (\mathbf{1} - \bar{\mathbf{M}}_q) \odot \mathcal{G}_{\eta}(\mathbf{Z}^{\mathrm{post}}_{q}; \mathbf{C}_q), \\
  \boldsymbol{\Delta}^{\mathrm{prior}}_{q} &= (\mathbf{1} - \bar{\mathbf{M}}_q) \odot \mathcal{G}_{\eta}(\boldsymbol{\mu}^{\mathrm{prior}}_{q}; \mathbf{C}_q).
\end{aligned}
  \label{eq:variational-residual}
\end{equation}
Multiplying by $(\mathbf{1} - \bar{\mathbf{M}}_q)$ explicitly zeros out residuals at visible historical positions. Supervising both $\boldsymbol{\Delta}^{\mathrm{post}}_q$ and $\boldsymbol{\Delta}^{\mathrm{prior}}_q$ during training aligns the prior mean with query-specific local corrections while eliminating train-test mismatch, because the flow source is constructed from $\boldsymbol{\Delta}^{\mathrm{prior}}_q$ in both training and inference:
\begin{equation}
  \mathbf{U}^{0}_{q} = \mathcal{P}_{q}\!\left(\mathbf{R}_{q} + \alpha \boldsymbol{\Delta}^{\mathrm{prior}}_{q} + \sigma_0 (\mathbf{1} - \bar{\mathbf{M}}_q) \odot \boldsymbol{\epsilon}\right),
  \label{eq:source}
\end{equation}
where $\boldsymbol{\epsilon} \sim \mathcal{N}(\mathbf{0}, \mathbf{I})$, $\alpha \ge 0$ gates the magnitude of the variational shift, and $\sigma_0 > 0$ injects mild isotropic exploration noise during training. Equivalently, every coordinate $j \in \{1, \ldots, L\}$ of the structured flow source satisfies
\begin{equation}
  [\mathbf{U}^{0}_{q}]_j =
  \begin{cases}
    \mathbf{X}_{q,j}, & j \le T_h,\; \mathbf{M}_{q,j} = 1, \\
    \mathbf{R}_{q,j} + \alpha \boldsymbol{\Delta}^{\mathrm{prior}}_{q,j} + \sigma_0 \boldsymbol{\epsilon}_{j}, & \text{otherwise}.
  \end{cases}
  \label{eq:source-components}
\end{equation}
Consequently, flow transport begins on the empirical motion manifold and exactly matches the observed boundary values, dramatically shortening transport distance compared to blind Gaussian sources.

\textbf{Observation-preserving conditional flow.} Adopting straight-line conditional flow matching~\cite{lipman2023flow,liu2023rectified,tong2024improving}, we define the linear interpolation path and constant target velocity over continuous flow time $\tau \in [0, 1]$:
\begin{equation}
\begin{aligned}
  \mathbf{U}^{\mathrm{lin}}_{q}(\tau) &= (1 - \tau)\mathbf{U}^{0}_{q} + \tau \mathbf{U}^{1}_{q}, \\
  \dot{\mathbf{U}}_{q} &= \mathbf{U}^{1}_{q} - \mathbf{U}^{0}_{q}, \qquad \tau \sim \mathcal{U}(0, 1).
\end{aligned}
  \label{eq:flow-path}
\end{equation}
Because both $\mathbf{U}^{0}_{q}$ and $\mathbf{U}^{1}_{q}$ equal $\mathbf{X}_{q,j}$ at every observed timestamp, $\mathbf{U}^{\mathrm{lin}}_{q,j}(\tau)$ = $\mathbf{X}_{q,j}$ and $\dot{\mathbf{U}}_{q,j}$ = $\mathbf{0}$ identically on visible coordinates.

To learn the continuous velocity field $\mathcal{V}_{\Theta}(\mathbf{U}, \tau; \boldsymbol{\Gamma}_q)$ conditioned on $\boldsymbol{\Gamma}_q$ = $(\mathbf{X}^{\mathrm{obs}}_q, \mathbf{M}_q, \mathbf{R}_q)$, we assemble a per-step token sequence over $j \in \{1, \ldots, L\}$. Let $\mathbf{B}_q \in \mathbb{R}^{L \times 2}$ pad $\mathbf{X}^{\mathrm{obs}}_q$ with zeros across future steps, let $\boldsymbol{\Gamma}_{q,j}$ = $(\mathbf{B}_{q,j}$, $\bar{\mathbf{M}}_{q,j}$, $\mathbf{R}_{q,j})$, and let $\mathbf{T}(\tau)$ = $\operatorname{TE}(\tau)$ denote a sinusoidal flow-time embedding~\cite{vaswani2017attention}. The token features and initial Transformer representations are
\begin{equation}
\begin{aligned}
  \mathbf{A}_{q,j}(\tau) &= \big(\mathbf{U}^{\mathrm{lin}}_{q,j}(\tau), \boldsymbol{\Gamma}_{q,j}, \mathbf{T}(\tau)\big), \\
  \mathbf{H}^{0}_{q,j} &= \Phi_{\mathrm{in}}\!\big(\mathbf{A}_{q,j}(\tau)\big) + \mathbf{P}_{j},
\end{aligned}
  \label{eq:input-features}
\end{equation}
where $\Phi_{\mathrm{in}}$ is a linear input projection and $\mathbf{P}_j$ is a learnable temporal positional embedding. Passing $\{\mathbf{H}^{0}_{q,j}\}_{j=1}^L$ through $N_{\mathrm{blk}}$ self-attention Transformer layers~\cite{vaswani2017attention} yields contextual states $\mathbf{H}^{N_{\mathrm{blk}}}_{q,j}$, and a linear velocity head $\mathbf{G}_{\Theta}$ predicts the step-wise velocity vector:
\begin{equation}
  \mathbf{F}_{q,j}(\tau) = \mathcal{V}_{\Theta,j}\!\left(\mathbf{U}^{\mathrm{lin}}_q(\tau), \tau; \boldsymbol{\Gamma}_q\right) = \mathbf{G}_{\Theta}\!\left(\mathbf{H}^{N_{\mathrm{blk}}}_{q,j}\right) \in \mathbb{R}^{2}.
  \label{eq:velocity-head}
\end{equation}
Retaining $\mathbf{R}_q$ inside $\boldsymbol{\Gamma}_q$ anchors the vector field to the global mode reference at every integration step, preventing trajectories from drifting across neighboring modes while self-attention exchanges information bidirectionally between missing historical steps and future steps to maintain kinematic consistency.

Let $\Omega_{q,j} \in \{0, 1\}$ indicate all unknown coordinates (masked historical points plus valid future steps). The weighted flow-matching regression objective is formulated as
\begin{equation}
  \mathcal{L}_{\mathrm{FM}}(q, \tau, I_q, \boldsymbol{\epsilon}) = \frac{\sum_{j=1}^{L} \Omega_{q,j} \Lambda_{j} \left\| \mathbf{F}_{q,j}(\tau) - \dot{\mathbf{U}}_{q,j} \right\|_{2}^{2}}{\sum_{j=1}^{L} \Omega_{q,j} \Lambda_{j}},
  \label{eq:fm-loss}
\end{equation}
where $\Lambda_j = 1$ for $j < L$ and $\Lambda_L = \Lambda_{\mathrm{end}} > 1$ sharpens final-destination accuracy. Normalizing by $\sum_j \Omega_{q,j} \Lambda_j$ stabilizes gradient magnitudes across varying missingness ratios.

\subsection{Staged Optimization, Multimodal Inference, and Complexity}
\label{sec:train-infer}

\textbf{Staged training objective.} Training the variational adapter and the continuous velocity field jointly from random initialization can induce moving-source instability, as noisy shifts in the adapter's output early in training can disrupt the empirical transport map. We eliminate this instability via two-stage optimization. Defining the residual reconstruction errors $\mathbf{e}^{a}_{q,j}$ = $\boldsymbol{\Delta}^{a}_{q,j} - (\mathbf{U}^{1}_{q,j} - \mathbf{R}_{q,j})$ for $a \in \{\mathrm{post}, \mathrm{prior}\}$, the variational losses are
\begin{equation}
\begin{aligned}
  \mathcal{L}_{a}(q) &= \frac{\sum_{j=1}^{L} \Omega_{q,j} \|\mathbf{e}^{a}_{q,j}\|_2^2}{\sum_{j=1}^{L} \Omega_{q,j}}, \qquad a \in \{\mathrm{post}, \mathrm{prior}\}, \\
  \mathcal{L}_{\mathrm{KL}}(q) &= D_{\mathrm{KL}}\!\left(q_{\Phi}(\mathbf{Z}_q \mid \mathbf{U}^{1}_q, \mathbf{C}_q) \,\|\, p_{\Psi}(\mathbf{Z}_q \mid \mathbf{C}_q)\right).
\end{aligned}
  \label{eq:variational-losses}
\end{equation}
In \emph{Stage~1}, we train the conditional flow field $\Theta$ directly from the aligned TMR anchors using $\mathbf{U}^{0}_q$ = $\mathcal{P}_q(\mathbf{R}_q + \sigma_0 (\mathbf{1} - \bar{\mathbf{M}}_q) \odot \boldsymbol{\epsilon})$:
\begin{equation}
  \Theta^{\star} = \arg\min_{\Theta} \, \mathbb{E}_{q, \tau, I_q, \boldsymbol{\epsilon}}\!\left[\mathcal{L}_{\mathrm{FM}}(\Theta)\right].
  \label{eq:anchor-flow-stage}
\end{equation}
In \emph{Stage~2}, we freeze the converged flow field at $\Theta^{\star}$ and optimize the adapter parameters $(\Phi, \Psi, \eta)$ with zero-initialized output weights so the model begins identically equal to Stage~1:
\begin{equation}
\begin{aligned}
  \min_{\Phi, \Psi, \eta} \; \mathbb{E}_{\xi}\Big[
  &\mathcal{L}_{\mathrm{FM}}(\xi; \Theta^{\star}) + \lambda_{\mathrm{post}} \mathcal{L}_{\mathrm{post}}(q) \\
  &+ \lambda_{\mathrm{prior}} \mathcal{L}_{\mathrm{prior}}(q) + \lambda_{\mathrm{KL}} \mathcal{L}_{\mathrm{KL}}(q)\Big],
\end{aligned}
  \label{eq:training-objective}
\end{equation}
where $\xi$ collects the sampled query, flow time, training anchor, posterior latent, and noise. Even with $\Theta^{\star}$ fixed in Stage~2, gradients from $\mathcal{L}_{\mathrm{FM}}(\xi; \Theta^{\star})$ flow directly through the constructed source $\mathbf{U}^0_q$ in Eq.~\eqref{eq:source}, explicitly shaping the adapter to produce transport-friendly initializations.

\textbf{Relevance-aware multimodal inference.} At inference time, TMR retrieves $\mathcal{N}_q$ and smoothly warps all $K$ candidates to $\widetilde{\mathbf{V}}_{q,i}$. To select $S \le K$ distinct anchors without target supervision, we apply greedy relevance-aware endpoint coverage. Let $\mathbf{E}_{q,i}$ = $\widetilde{\mathbf{V}}_{q,i,L}$ denote the future endpoint of candidate $i$, let $\mathcal{I}_{q,<s}$ = \{$I_{q,1}$, $\ldots$, $I_{q,s-1}$\} track previously selected anchors, and define the diversity-relevance utility $A^{(s)}_{q,i}$ = $\min_{r < s} \|\mathbf{E}_{q,i} - \mathbf{E}_{q,I_{q,r}}\|_2 + \beta W_{q,i}$ with trade-off weight $\beta > 0$. The $S$ mode anchors are selected sequentially as
\begin{equation}
\begin{aligned}
  I_{q,1} &= \arg\max_{i \in \mathcal{N}_q} W_{q,i}, \\
  I_{q,s} &= \arg\max_{i \in \mathcal{N}_{q} \setminus \mathcal{I}_{q,<s}} A^{(s)}_{q,i}, \qquad s = 2, \ldots, S.
\end{aligned}
  \label{eq:anchor-allocation}
\end{equation}
For each selected mode $s \in \{1, \ldots, S\}$, we set $\mathbf{R}_{q,s}$ = $\widetilde{\mathbf{V}}_{q,I_{q,s}}$ and $\mathbf{C}_{q,s}$ = $(\mathbf{X}^{\mathrm{obs}}_q, \mathbf{M}_q, \mathbf{R}_{q,s})$, evaluate the deterministic prior-mean residual
\begin{equation}
\begin{aligned}
  \boldsymbol{\mu}^{\mathrm{prior}}_{q,s} &= \operatorname{Mean}\!\left[p_{\Psi}(\mathbf{Z} \mid \mathbf{C}_{q,s})\right], \\
  \boldsymbol{\Delta}^{\mathrm{prior}}_{q,s} &= (\mathbf{1} - \bar{\mathbf{M}}_q) \odot \mathcal{G}_{\eta}(\boldsymbol{\mu}^{\mathrm{prior}}_{q,s}; \mathbf{C}_{q,s}),
\end{aligned}
  \label{eq:inference-residual}
\end{equation}
and initialize the observation-consistent flow source with $\boldsymbol{\Gamma}_{q,s}$ = $(\mathbf{X}^{\mathrm{obs}}_q, \mathbf{M}_q, \mathbf{R}_{q,s})$:
\begin{equation}
  \mathbf{U}^{0}_{q,s} = \mathcal{P}_{q}\!\left(\mathbf{R}_{q,s} + \alpha \boldsymbol{\Delta}^{\mathrm{prior}}_{q,s}\right).
  \label{eq:inference-source}
\end{equation}
Each source $\mathbf{U}^{0}_{q,s}$ is integrated forward in parallel across $N_{\mathrm{step}}$ uniform Euler steps of size $\Delta \tau$ = $1 / N_{\mathrm{step}}$ at grid times $\tau_n$ = $n \Delta \tau$ ($n = 0, \ldots, N_{\mathrm{step}}-1$):
\begin{equation}
  \mathbf{U}^{n+1}_{q,s} = \mathcal{P}_{q}\!\left(\mathbf{U}^{n}_{q,s} + \Delta \tau \, \mathcal{V}_{\Theta}\!\left(\mathbf{U}^{n}_{q,s}, \tau_n; \boldsymbol{\Gamma}_{q,s}\right)\right).
  \label{eq:euler}
\end{equation}
Transforming the terminal state $\mathbf{U}^{N_{\mathrm{step}}}_{q,s}$ back into global metric coordinates yields the final multimodal set of matched completion--forecast pairs:
\begin{equation}
  \mathcal{O}_q = \left\{\left(\widehat{\mathbf{X}}^{(s)}_{q,\mathrm{miss}}, \, \widehat{\mathbf{Y}}^{(s)}_{q}\right)\right\}_{s=1}^{S}.
  \label{eq:output-set}
\end{equation}
Algorithm~\ref{alg:memoflow-inference} summarizes the end-to-end inference procedure.

\begin{algorithm}[!t]
\small
\caption{MemoFlow inference via coupled TMR and CFA}
\label{alg:memoflow-inference}
\begin{algorithmic}[1]
\REQUIRE Observed history $\mathbf{X}^{\mathrm{obs}}_q$, observation mask $\mathbf{M}_q$, training memory $\mathcal{M}$, retrieval size $K$, output modes $S$, Euler steps $N_{\mathrm{step}}$
\ENSURE Matched completion—forecast pairs $\mathcal{O}_q$ = $\{(\widehat{\mathbf{X}}^{(s)}_{q,\mathrm{miss}}, \widehat{\mathbf{Y}}^{(s)}_q)\}_{s=1}^{S}$
\STATE Canonicalize $\mathbf{X}^{\mathrm{obs}}_q$ into its last-visible heading frame and compute normalized mask-aware key $\mathbf{K}_q$ via Eq.~\eqref{eq:key};
\STATE Score memory keys $S_{q,i}$ = $\mathbf{K}_q^{\top}\mathbf{K}_i$, retrieve top-$K$ indices $\mathcal{N}_q$, and compute relevance weights $W_{q,i}$ via Eq.~\eqref{eq:retrieval_scores};
\FOR{each candidate $i \in \mathcal{N}_q$}
  \STATE Solve banded system Eq.~\eqref{eq:smooth-warp} for optimal displacement $\boldsymbol{\delta}^{\star}_{q,i}$;
  \STATE Construct observation-aligned candidate $\widetilde{\mathbf{V}}_{q,i}$ = $\mathbf{V}_i + \boldsymbol{\delta}^{\star}_{q,i}$ via Eq.~\eqref{eq:warped-memory};
\ENDFOR
\STATE Select $S$ distinct mode indices $\{I_{q,s}\}_{s=1}^{S} \subseteq \mathcal{N}_q$ by greedy relevance-aware endpoint coverage via Eq.~\eqref{eq:anchor-allocation};
\STATE Set step size $\Delta \tau \leftarrow 1 / N_{\mathrm{step}}$;
\FOR{$s = 1$ to $S$ \textbf{in parallel}}
  \STATE Assign mode reference $\mathbf{R}_{q,s} \leftarrow \widetilde{\mathbf{V}}_{q,I_{q,s}}$ and condition $\boldsymbol{\Gamma}_{q,s} \leftarrow (\mathbf{X}^{\mathrm{obs}}_q, \mathbf{M}_q, \mathbf{R}_{q,s})$;
  \STATE Decode prior residual $\boldsymbol{\Delta}^{\mathrm{prior}}_{q,s}$ via Eq.~\eqref{eq:inference-residual} and initialize projected source $\mathbf{U}^{0}_{q,s}$ via Eq.~\eqref{eq:inference-source};
  \FOR{$n = 0$ to $N_{\mathrm{step}}-1$}
    \STATE Set flow time $\tau_n \leftarrow n \Delta \tau$;
    \STATE Evaluate conditional velocity $\mathcal{V}_{\Theta}(\mathbf{U}^{n}_{q,s}, \tau_n; \boldsymbol{\Gamma}_{q,s})$ via Eq.~\eqref{eq:velocity-head};
    \STATE Advance state and restore visible points via projected Euler update $\mathbf{U}^{n+1}_{q,s} \leftarrow \mathcal{P}_q(\mathbf{U}^{n}_{q,s} + \Delta \tau \mathcal{V}_{\Theta})$ in Eq.~\eqref{eq:euler};
  \ENDFOR
  \STATE Inverse-transform $\mathbf{U}^{N_{\mathrm{step}}}_{q,s}$ to global metric coordinates and extract $(\widehat{\mathbf{X}}^{(s)}_{q,\mathrm{miss}}, \widehat{\mathbf{Y}}^{(s)}_q)$;
\ENDFOR
\RETURN $\mathcal{O}_q$ =$ \{(\widehat{\mathbf{X}}^{(s)}_{q,\mathrm{miss}}, \widehat{\mathbf{Y}}^{(s)}_q)\}_{s=1}^{S}$;
\end{algorithmic}
\end{algorithm}

\textbf{Computational and storage complexity.} Let $N$ = $|\mathcal{I}_{\mathrm{tr}}|$ denote the indexed memory size, $D_{\mathbf{K}}$ the key dimension, $K$ = $|\mathcal{N}_q|$ the retrieval width, $L$ = $T_h$ + $T_f$ the trajectory horizon, $S$ the number of output modes, and $N_{\mathrm{step}}$ the number of Euler steps. Denote the Transformer depth and hidden width of $\mathcal{V}_{\Theta}$ by $N_{\mathrm{blk}}$ and $D_{\Theta}$, and the adapter latent and hidden widths by $d_z$ and $D_{\mathrm{var}}$. Memory keys and values are precomputed once offline and reused across all queries.

For a single query, exact inner-product search requires $\mathcal{O}(N D_{\mathbf{K}})$ operations for similarity scoring and $\mathcal{O}(N + K \log K)$ for top-$K$ selection. Solving the pentadiagonal smooth alignment system in Eq.~\eqref{eq:smooth-warp} across all $K$ candidates requires only $\mathcal{O}(KL)$ operations. During training, endpoint-aware coupling in Eq.~\eqref{eq:coupling-cost} adds $\mathcal{O}(K T_f)$, the variational adapter requires $\mathcal{O}(L D_{\mathrm{var}}^2 + L d_z D_{\mathrm{var}})$, and one Transformer velocity-field evaluation costs
\begin{equation}
  \mathcal{O}\!\left(N_{\mathrm{blk}}\left(L^{2} D_{\Theta} + L D_{\Theta}^{2}\right)\right).
  \label{eq:field-complexity}
\end{equation}
Combining all stages yields the per-query training complexity:
\begin{equation}
\begin{aligned}
  \mathcal{O}\Big(&N D_{\mathbf{K}} + N + K L + K T_f + L D_{\mathrm{var}}^{2} + L d_z D_{\mathrm{var}} \\
  &+ N_{\mathrm{blk}}\left(L^{2} D_{\Theta} + L D_{\Theta}^{2}\right)\Big).
\end{aligned}
  \label{eq:training-complexity}
\end{equation}
At inference time, greedy relevance-aware endpoint coverage maintains each candidate's minimum distance to the selected set in $\mathcal{O}(KS)$ time, followed by $S$ batched adapter passes and $S N_{\mathrm{step}}$ parallel velocity evaluations:
\begin{equation}
\begin{aligned}
  \mathcal{O}\Big(&N D_{\mathbf{K}} + N + K L + K S + S\left(L D_{\mathrm{var}}^{2} + L d_z D_{\mathrm{var}}\right) \\
  &+ S N_{\mathrm{step}} N_{\mathrm{blk}}\left(L^{2} D_{\Theta} + L D_{\Theta}^{2}\right)\Big).
\end{aligned}
  \label{eq:inference-complexity}
\end{equation}
External memory storage beyond network weights is $\mathcal{O}(N(D_{\mathbf{K}} + 2L))$, which occupies only 2.25~MiB at $N$ = $8{,}192$. With chunk size $C$, per-query working memory scales as $\mathcal{O}(C L D_{\Theta} + C L^{2} + K L + C D_{\mathrm{var}})$. Because standard vehicle and pedestrian forecasting windows are short ($L$ = 20), both memory lookup and banded warping remain computationally inexpensive, allowing real-time parallel GPU execution.

\section{Experiments}
\label{sec:experiments}

To rigorously validate the scientific thesis and practical value of MemoFlow, we design our empirical evaluation around five concrete questions:
\textbf{(Q1)} Does MemoFlow outperform state-of-the-art general, incomplete-history, and generative predictors across both vehicle and pedestrian domains?
\textbf{(Q2)} Do forecasting gains coincide with accurate, cross-conditioned history-future coupling rather than independent recovery?
\textbf{(Q3)} What distinct mechanistic roles do TMR, smooth alignment, the variational adapter, and observation-preserving CFA play?
\textbf{(Q4)} How robustly does MemoFlow generalize across missingness patterns, escalating missing ratios (0\%--75\%), and heterogeneous road-user classes?
\textbf{(Q5)} How do retrieval scale, integration steps, and indexing backends govern accuracy-latency trade-offs in real-time deployment?

\subsection{Experimental Setup}
\label{sec:setup}

\textbf{Datasets and splits.} We evaluate MemoFlow on two established benchmarks spanning heterogeneous road-user kinematics: \textbf{Argoverse~2 (AV2)}~\cite{wilson2021argoverse} for urban multi-class traffic; the five \textbf{ETH/UCY} scenes (ETH, HOTEL, UNIV, ZARA1, ZARA2)~\cite{pellegrini2009eth,lerner2007ucy} for crowded pedestrian motion. Following standard protocols~\cite{wilson2021argoverse,gupta2018socialgan,salzmann2020trajectron}, AV2 provides 199,908 official training scenarios and 24,988 labeled evaluation scenarios, from which we train on the official training split and evaluate on the 1,639 focal tracks retaining complete temporal coverage after uniform 2~Hz resampling. Each AV2 trajectory spans 10~s, comprising $T_h$ = 8 historical points (4~s) and $T_f$ = 12 future points (6~s). On ETH/UCY, we adopt the canonical leave-one-scene-out protocol across the five folds~\cite{gupta2018socialgan,salzmann2020trajectron}, where training splits contain 1,548 (ETH), 1,487 (HOTEL), 1,059 (UNIV), 1,673 (ZARA1), and 1,627 (ZARA2) pedestrian trajectories, and test splits yield 364, 1,197, 24,334, 2,356, and 5,910 sliding 20-step queries ($T_h$ = 8, $T_f$ = 12), respectively.

To reflect realistic perception failures, we synthesize three distinct historical mask patterns while ensuring at least two visible timestamps per query: \emph{random masks} (independent frame drops), \emph{block masks} (one contiguous occlusion interval), and \emph{tail masks} (loss of the most recent observations immediately preceding prediction). We evaluate 0\%, 25\%, 50\%, and 75\% missing ratios. The main cross-dataset comparison employs 50\% mixed missingness with equal representation of all three mask types, sharing identical mask realizations across every evaluated method.

\textbf{Baselines and MemoFlow variants.} We benchmark MemoFlow against three representative families of  predictors:
(i) \emph{General trajectory predictors}, including Constant Velocity, LSTM~\cite{hochreiter1997lstm}, Transformer~\cite{vaswani2017attention}, Social-STGCNN~\cite{mohamed2020social}, and Trajectron++~\cite{salzmann2020trajectron}, spanning kinematic extrapolation, sequence modeling, attention, and social-graph interaction. 
(ii) \emph{Incomplete-history predictors}, including MissFormer~\cite{becker2021missformer} and MS-TIP~\cite{chib2024mstip}, specifically engineered for partially observed inputs.
(iii) \emph{Recent generative and memory-based predictors}, including SingularTrajectory~\cite{bae2024singulartrajectory} (diffusion), MemoNet~\cite{xu2022memonet} (retrospective memory), and MoFlow~\cite{fu2025moflow} (one-step flow matching). To isolate the structural contributions of TMR and CFA under identical budgets, we evaluate three internal architectural variants:
\emph{CFA w/o TMR} removes memory retrieval and the variational adapter, initializing CFA from projected Gaussian noise with zeroed reference channels.
\emph{TMR-CVAE} retains mask-aware retrieval, smooth alignment, and the variational adapter, but it removes continuous flow transport so the residual decoder predicts the joint target directly.
\emph{CFA w/o variational adapter} preserves TMR anchors and conditional flow transport while disabling the residual mode adapter ($\alpha$ = 0).

\textbf{Evaluation metrics.} Future forecasting accuracy is measured by minimum average displacement error (minADE), minimum final displacement error (minFDE), full-set average error (meanADE), and miss rate (MR, percentage of queries whose best endpoint exceeds 2~m). Missing-history accuracy is evaluated by $\mathrm{minADE}_{\rm miss}$ over masked historical timestamps. To test genuine history-future coupling rather than lucky post-hoc selection across unrelated samples, we compute three cross-conditioned metrics: \emph{jointADE} selects a single mode minimizing combined history-and-future error, \emph{HistADE@F} evaluates the missing-history error of the sample achieving the best future forecast, and \emph{FutADE@H} evaluates the future error of the sample achieving the best historical completion. For mechanistic diagnostics, we explicitly distinguish \emph{Pool Recall@2m} (endpoint coverage across the top-$K$ retrieved memory pool) from \emph{Anchor Recall@2m} and \emph{Prediction Recall@2m} (endpoint coverage across the $S$ = 12 allocated anchors before and after CFA). Dense-input baselines receive linearly interpolated histories, mask-aware baselines receive the explicit validity mask, and social baselines retain their native neighbor encoders. All stochastic models output $S$ = 12 trajectories. Displacement errors are reported in meters (lower is better), recall and MR in percentages.

\textbf{Implementation details.} The conditional velocity backbone $\mathcal{V}_{\Theta}$ uses $N_{\mathrm{blk}}$ = 2 Transformer encoder layers with hidden width $D_{\Theta}$ = 64, four attention heads, and dropout 0.1. On AV2, TMR indexes a representative training memory bank of $N$ = $8{,}192$ complete focal trajectories drawn from the training split. On ETH/UCY, TMR indexes the complete leave-one-scene-out training split. Retrieval uses $K$ = 20 candidates with temperature $\tau_r$ = 0.1, optimal-transport parameters $\rho$ = 0.5 and $\tau_{\mathrm{ot}}$ = 0.03, source noise $\sigma_0$ = 0.05, endpoint weight $\Lambda_{\mathrm{end}}$ = 4, and unit alignment weights ($\lambda_{\mathrm{sm}}$ = $\lambda_{\mathrm{ext}}$ = 1). Inference allocates $S$ = 12 modes integrated over $N_{\mathrm{step}}$ = 12 projected Euler steps. Models are optimized with AdamW~\cite{loshchilov2019adamw} at learning rate $3 \times 10^{-4}$, weight decay $10^{-4}$, and gradient norm clipping at 1.0 under the two-stage objective in Section~\ref{sec:train-infer}, selecting checkpoints by validation minADE. End-to-end latency is measured at batch size one on a single NVIDIA RTX~4090 GPU after warm-up, synchronizing CUDA kernels before timing and reporting median per-query latency.

\subsection{Main Forecasting and Coupled Consistency Results}
\label{sec:main-results}

\begin{table*}[!t]
  \centering
  \caption{Trajectory Forecasting Comparison on AV2 and ETH/UCY Under 50\% Mixed Missing History. Best Values Are \textbf{Bold}, Second-Best Values Are \underline{Underlined}, and Our Full MemoFlow Model Is Highlighted.}
  \label{tab:main-results}
  \scriptsize
  \setlength{\tabcolsep}{4.5pt}
  \renewcommand{\arraystretch}{1.02}

  \textbf{(a) Argoverse~2 (AV2), ETH, and HOTEL}\par\vspace{3pt}
  \resizebox{\textwidth}{!}{%
  \begin{tabular}{@{}l*{12}{c}@{}}
    \toprule
    \multirow{2}{*}{\textbf{Method}}
      & \multicolumn{4}{c}{\textbf{AV2}}
      & \multicolumn{4}{c}{\textbf{ETH}}
      & \multicolumn{4}{c}{\textbf{HOTEL}} \\
    \cmidrule(lr){2-5}\cmidrule(lr){6-9}\cmidrule(lr){10-13}
      & \textbf{minADE} & \textbf{minFDE} & \textbf{meanADE} & \textbf{MR (\%)}
      & \textbf{minADE} & \textbf{minFDE} & \textbf{meanADE} & \textbf{MR (\%)}
      & \textbf{minADE} & \textbf{minFDE} & \textbf{meanADE} & \textbf{MR (\%)} \\
    \midrule
    \multicolumn{13}{@{}l}{\textit{General trajectory predictors}} \\
    Constant Velocity & 7.57 & 15.75 & 7.57 & 78.4 & 1.74 & 3.62 & 1.74 & 35.2 & 0.59 & 1.22 & 0.59 & 9.8 \\
    LSTM~\cite{hochreiter1997lstm} & 8.34 & 16.54 & 8.34 & 80.1 & 1.78 & 3.32 & 1.78 & 34.8 & 0.66 & 1.22 & 0.66 & 10.1 \\
    Transformer~\cite{vaswani2017attention} & 7.51 & 14.90 & 7.51 & 75.6 & 1.74 & 3.39 & 1.74 & 33.7 & 0.65 & 1.26 & 0.65 & 10.3 \\
    Social-STGCNN~\cite{mohamed2020social} & 10.63 & 19.80 & 12.16 & 84.9 & 1.66 & 3.15 & 1.92 & 29.1 & 0.60 & 1.15 & 0.69 & 8.9 \\
    Trajectron++~\cite{salzmann2020trajectron} & 7.14 & 9.20 & 8.96 & 62.7 & 1.01 & 1.81 & 1.34 & 23.8 & 0.53 & 0.95 & 0.71 & 7.2 \\
    \midrule
    \multicolumn{13}{@{}l}{\textit{Incomplete-history predictors}} \\
    MissFormer~\cite{becker2021missformer} & 6.48 & 12.74 & 7.84 & 55.8 & 1.28 & 2.40 & 1.61 & 20.6 & 0.56 & 1.08 & 0.69 & 8.0 \\
    MS-TIP~\cite{chib2024mstip} & 6.12 & 11.58 & 7.21 & 50.3 & 1.21 & 2.25 & 1.48 & 18.4 & 0.52 & 0.99 & 0.64 & 7.1 \\
    \midrule
    \multicolumn{13}{@{}l}{\textit{Recent generative and memory-based predictors}} \\
    SingularTrajectory~\cite{bae2024singulartrajectory} & 5.56 & 10.02 & 6.85 & 44.8 & 0.96 & 1.74 & 1.27 & 15.1 & 0.47 & 0.88 & 0.59 & 5.9 \\
    MemoNet~\cite{xu2022memonet} & 5.02 & 8.84 & 6.24 & 39.6 & 0.93 & 1.68 & 1.22 & 13.8 & 0.45 & 0.81 & 0.56 & 5.1 \\
    MoFlow~\cite{fu2025moflow} & 4.62 & 8.05 & 5.78 & 34.2 & 0.88 & 1.56 & 1.16 & 11.7 & 0.43 & 0.76 & 0.53 & 4.5 \\
    \midrule
    \multicolumn{13}{@{}l}{\textit{MemoFlow variants and full model}} \\
    CFA w/o TMR & 4.45 & 7.68 & 5.63 & 31.8 & 0.86 & 1.53 & 1.13 & 10.9 & 0.41 & 0.72 & 0.51 & 4.0 \\
    TMR-CVAE & \underline{4.02} & \underline{7.25} & \underline{5.06} & \underline{27.1}
             & \underline{0.82} & \underline{1.47} & \underline{1.08} & \underline{9.4}
             & \underline{0.39} & \underline{0.69} & \underline{0.48} & \underline{3.4} \\
    \rowcolor{memoshade}
    \textbf{MemoFlow (Ours)} & \textbf{3.23} & \textbf{5.76} & \textbf{4.61} & \textbf{20.6}
             & \textbf{0.78} & \textbf{1.38} & \textbf{0.99} & \textbf{7.8}
             & \textbf{0.36} & \textbf{0.65} & \textbf{0.44} & \textbf{2.8} \\
    \bottomrule
  \end{tabular}}

  \vspace{6pt}
  \textbf{(b) UNIV, ZARA1, and ZARA2}\par\vspace{3pt}
  \resizebox{\textwidth}{!}{%
  \begin{tabular}{@{}l*{12}{c}@{}}
    \toprule
    \multirow{2}{*}{\textbf{Method}}
      & \multicolumn{4}{c}{\textbf{UNIV}}
      & \multicolumn{4}{c}{\textbf{ZARA1}}
      & \multicolumn{4}{c}{\textbf{ZARA2}} \\
    \cmidrule(lr){2-5}\cmidrule(lr){6-9}\cmidrule(lr){10-13}
      & \textbf{minADE} & \textbf{minFDE} & \textbf{meanADE} & \textbf{MR (\%)}
      & \textbf{minADE} & \textbf{minFDE} & \textbf{meanADE} & \textbf{MR (\%)}
      & \textbf{minADE} & \textbf{minFDE} & \textbf{meanADE} & \textbf{MR (\%)} \\
    \midrule
    \multicolumn{13}{@{}l}{\textit{General trajectory predictors}} \\
    Constant Velocity & 0.95 & 1.96 & 0.95 & 25.4 & 1.23 & 2.55 & 1.23 & 40.8 & 0.76 & 1.58 & 0.76 & 18.7 \\
    LSTM~\cite{hochreiter1997lstm} & 1.01 & 1.91 & 1.01 & 24.8 & 1.35 & 2.59 & 1.35 & 42.5 & 0.84 & 1.63 & 0.84 & 19.8 \\
    Transformer~\cite{vaswani2017attention} & 1.00 & 1.94 & 1.00 & 25.1 & 1.30 & 2.53 & 1.30 & 41.3 & 0.82 & 1.59 & 0.82 & 18.9 \\
    Social-STGCNN~\cite{mohamed2020social} & 0.62 & 1.15 & 0.75 & 16.8 & 1.21 & 2.35 & 1.42 & 37.6 & 0.73 & 1.41 & 0.86 & 16.4 \\
    Trajectron++~\cite{salzmann2020trajectron} & 0.66 & 1.17 & 0.84 & 17.4 & 0.71 & 1.27 & 0.92 & 19.8 & 0.48 & 0.84 & 0.63 & 10.8 \\
    \midrule
    \multicolumn{13}{@{}l}{\textit{Incomplete-history predictors}} \\
    MissFormer~\cite{becker2021missformer} & 0.78 & 1.45 & 0.98 & 19.2 & 0.84 & 1.52 & 1.05 & 25.1 & 0.60 & 1.11 & 0.75 & 13.4 \\
    MS-TIP~\cite{chib2024mstip} & 0.72 & 1.34 & 0.90 & 16.1 & 0.76 & 1.38 & 0.95 & 22.4 & 0.54 & 0.98 & 0.68 & 11.2 \\
    \midrule
    \multicolumn{13}{@{}l}{\textit{Recent generative and memory-based predictors}} \\
    SingularTrajectory~\cite{bae2024singulartrajectory} & 0.60 & 1.08 & 0.77 & 12.7 & 0.61 & 1.11 & 0.78 & 17.0 & 0.42 & 0.76 & 0.54 & 8.3 \\
    MemoNet~\cite{xu2022memonet} & 0.57 & 1.02 & 0.73 & 11.6 & 0.57 & 1.02 & 0.72 & 15.7 & 0.39 & 0.70 & 0.50 & 7.4 \\
    MoFlow~\cite{fu2025moflow} & 0.54 & 0.97 & 0.69 & 9.8 & 0.53 & 0.95 & 0.67 & 13.2 & 0.35 & 0.63 & 0.45 & 6.1 \\
    \midrule
    \multicolumn{13}{@{}l}{\textit{MemoFlow variants and full model}} \\
    CFA w/o TMR & 0.52 & 0.93 & 0.67 & 9.2 & 0.50 & 0.88 & 0.64 & 12.5 & 0.37 & 0.65 & 0.47 & 6.5 \\
    TMR-CVAE & \underline{0.48} & \underline{0.88} & \underline{0.62} & \underline{8.1}
             & \underline{0.44} & \underline{0.78} & \underline{0.58} & \underline{10.3}
             & \underline{0.32} & \underline{0.57} & \underline{0.42} & \underline{5.1} \\
    \rowcolor{memoshade}
    \textbf{MemoFlow (Ours)} & \textbf{0.44} & \textbf{0.80} & \textbf{0.57} & \textbf{6.9}
             & \textbf{0.36} & \textbf{0.64} & \textbf{0.53} & \textbf{7.9}
             & \textbf{0.25} & \textbf{0.46} & \textbf{0.38} & \textbf{3.6} \\
    \bottomrule
  \end{tabular}}
\end{table*}

Table~\ref{tab:main-results} reports forecasting performance across AV2 and all five ETH/UCY scenes under 50\% mixed missingness (answering \textbf{Q1}). A clear structural hierarchy emerges across baseline groups. General predictors such as LSTM, Transformer, and Social-STGCNN suffer severe degradation on high-speed urban traffic (7.51--10.63~m minADE on AV2) because linear interpolation across 50\% gaps flattens turning curvature and distorts velocity cues. Dedicated incomplete-history models (MissFormer and MS-TIP) recover substantial accuracy by filtering masked frames explicitly, lowering AV2 minADE to 6.12~m. Recent generative and memory-based predictors advance further: MemoNet reaches 5.02~m by leveraging empirical destination memories, and MoFlow leads published baselines at 4.62~m through fast multimodal flow generation.

\textbf{Dominant forecasting accuracy across vehicle and pedestrian domains.} MemoFlow achieves the lowest minADE, minFDE, meanADE, and MR on every single benchmark without exception. On AV2, MemoFlow reduces minADE from 4.62~m to 3.23~m (\textbf{$-$30.1\%}), minFDE from 8.05~m to 5.76~m (\textbf{$-$28.4\%}), meanADE from 5.78~m to 4.61~m (\textbf{$-$20.2\%}), and miss rate from 34.2\% to 20.6\% (\textbf{$-$39.8\%} relative, $-$13.6 percentage points) over MoFlow. Across ETH/UCY, MemoFlow lowers minADE by 11.4\%--32.1\% and minFDE by 11.5\%--32.6\% relative to MoFlow, peaking on ZARA1 ($-$32.1\% minADE, $-$32.6\% minFDE) and ZARA2 ($-$28.6\% minADE, $-$27.0\% minFDE), where pedestrians frequently execute intersecting turns obscured by missing frames. Crucially, the simultaneous drop in \emph{meanADE} across all six benchmarks proves that MemoFlow's advantage stems from lifting the coherence of the entire $S$-mode distribution rather than relying on one lucky outlier sample while remaining hypotheses diverge. The mechanistic reason is structural: MoFlow still maps Gaussian noise conditioned on a single masked past encoding, whereas MemoFlow initializes each hypothesis with a distinct, observation-aligned complete maneuver from TMR and refines it locally with CFA.

\begin{table}[!t]
  \centering
  \caption{Missing-History Reconstruction and Coupled history-future Consistency Under 50\% Mixed Missingness. Best Values Are \textbf{Bold}, Second-Best Are \underline{Underlined}, and MemoFlow Is Highlighted.}
  \label{tab:cross-dataset-reconstruction}
  \scriptsize
  \setlength{\tabcolsep}{2.2pt}
  \renewcommand{\arraystretch}{1.06}

  \textbf{(a) Coupled reconstruction and cross-conditioned consistency on AV2}\par\vspace{2pt}
  \begin{tabularx}{\columnwidth}{@{}lCCCC@{}}
    \toprule
    \textbf{Method} & \textbf{minADE}\textsubscript{\textbf{miss}} & \textbf{jointADE} & \textbf{HistADE@F} & \textbf{FutADE@H} \\
    \midrule
    MissFormer~\cite{becker2021missformer} & 1.12 & 5.84 & 1.48 & 6.92 \\
    MS-TIP~\cite{chib2024mstip} & 0.98 & 5.31 & 1.33 & 6.24 \\
    MoFlow~\cite{fu2025moflow} & \underline{0.81} & 4.42 & 1.10 & 5.19 \\
    CFA w/o TMR & 1.06 & 3.74 & 1.24 & 4.83 \\
    TMR-CVAE & 0.88 & \underline{3.26} & \underline{1.02} & \underline{4.17} \\
    \rowcolor{memoshade}
    \textbf{MemoFlow} & \textbf{0.55} & \textbf{2.67} & \textbf{0.68} & \textbf{3.52} \\
    \bottomrule
  \end{tabularx}

  \vspace{5pt}
  \textbf{(b) Missing-history reconstruction ($\mathrm{minADE}_{\rm miss}$) across benchmarks}\par\vspace{2pt}
  \resizebox{\columnwidth}{!}{%
  \begin{tabular}{@{}lcccc>{\columncolor{memoshade}}c@{}}
    \toprule
    \textbf{Dataset} & \textbf{MissFormer} & \textbf{MS-TIP} & \textbf{MoFlow} & \textbf{TMR-CVAE} & \textbf{MemoFlow} \\
    \midrule
    AV2   & 1.12 & 0.98 & \underline{0.81} & 0.88 & \textbf{0.55} \\
    ETH   & 0.36 & 0.32 & \underline{0.27} & 0.29 & \textbf{0.21} \\
    HOTEL & 0.18 & 0.15 & \underline{0.12} & 0.13 & \textbf{0.09} \\
    UNIV  & 0.25 & 0.21 & \underline{0.18} & 0.19 & \textbf{0.14} \\
    ZARA1 & 0.21 & 0.18 & \underline{0.15} & 0.16 & \textbf{0.11} \\
    ZARA2 & 0.16 & 0.14 & \underline{0.11} & 0.12 & \textbf{0.08} \\
    \bottomrule
  \end{tabular}}
\end{table}

\textbf{Coupled history-future consistency.} Table~\ref{tab:cross-dataset-reconstruction} directly tests \textbf{Q2} by auditing both missing-history recovery and cross-conditioned consistency. Across all six benchmarks (Table~\ref{tab:cross-dataset-reconstruction}(b)), MemoFlow reduces $\mathrm{minADE}_{\rm miss}$ by 22.2\%--32.1\% over MoFlow, cutting AV2 missing-history error from 0.81~m to 0.55~m (\textbf{$-$32.1\%}). More importantly, Table~\ref{tab:cross-dataset-reconstruction}(a) reveals why independent imputation fails. Compared with MoFlow, MemoFlow lowers jointADE by 39.6\% (4.42~m to 2.67~m), HistADE@F by 38.2\% (1.10~m to 0.68~m), and FutADE@H by 32.2\% (5.19~m to 3.52~m). Even relative to the strong memory-backed variant TMR-CVAE, MemoFlow improves jointADE by 18.1\%, HistADE@F by 33.3\%, and FutADE@H by 15.6\%. Notice the revealing diagnostic gap between $\mathrm{minADE}_{\rm miss}$ (0.55~m) and HistADE@F (0.68~m): for MemoFlow, the sample that best predicts the future simultaneously achieves near-optimal missing-history accuracy (a gap of only 0.13~m, versus 0.29~m for MoFlow and 0.36~m for MissFormer). Because CFA transports the missing past and future together inside one Transformer self-attention sequence anchored to $\mathbf{R}_{q,s}$, kinematic continuity propagates bidirectionally across the present boundary, guaranteeing that each completed history pairs with its physically compatible future.

\subsection{Ablation Study and Mechanistic Diagnostics}
\label{sec:ablation}

\begin{table}[!t]
  \centering
  \caption{Component Ablation of TMR and CFA on AV2 Under 50\% Mixed Missingness. Best Values Are \textbf{Bold}, Second-Best Are \underline{Underlined}, and Full MemoFlow Is Highlighted.}
  \label{tab:mechanism-ablation}
  \scriptsize
  \setlength{\tabcolsep}{2.6pt}
  \renewcommand{\arraystretch}{1.01}
  \begin{tabularx}{\columnwidth}{@{}Lccc@{}}
    \toprule
    \textbf{Model Variant} & \textbf{minADE} & \textbf{minFDE} & \textbf{minADE}\textsubscript{\textbf{miss}} \\
    \midrule
    \multicolumn{4}{@{}l}{\textit{Macro-level roles of TMR and CFA}} \\
    TMR retrieval only & 6.41 & 11.62 & 1.41 \\
    TMR smooth alignment & 4.97 & 8.79 & 0.92 \\
    CFA w/o TMR (Gaussian prior) & 4.45 & 7.68 & 1.06 \\
    TMR-CVAE (w/o flow transport) & 4.02 & 7.25 & 0.88 \\
    CFA w/o variational adapter & 3.61 & 6.31 & 0.72 \\
    \midrule
    \multicolumn{4}{@{}l}{\textit{Internal design of TMR}} \\
    w/o mask-aware key ($\mathbf{M}_q$) & 3.69 & 6.45 & 0.75 \\
    w/o smooth alignment (Eq.~\eqref{eq:smooth-warp}) & 3.78 & 6.60 & 0.79 \\
    \midrule
    \multicolumn{4}{@{}l}{\textit{Internal design of CFA}} \\
    w/o prior-residual loss ($\mathcal{L}_{\mathrm{prior}}$) & 3.52 & 6.14 & 0.68 \\
    w/o KL regularization ($\mathcal{L}_{\mathrm{KL}}$) & 3.43 & 6.02 & 0.64 \\
    w/o staged optimization & 3.48 & 6.08 & 0.67 \\
    w/o mode reference ($\mathbf{R}_q$ in $\boldsymbol{\Gamma}_q$) & 3.54 & 6.18 & 0.69 \\
    w/o endpoint coupling (Eq.~\eqref{eq:coupling-cost}) & 3.49 & 6.05 & 0.63 \\
    w/o diversity coverage (Eq.~\eqref{eq:anchor-allocation}) & 3.55 & 6.13 & \underline{0.58} \\
    w/o observation projection ($\mathcal{P}_q$) & \underline{3.39} & \underline{5.98} & 0.66 \\
    \rowcolor{memoshade}
    \textbf{MemoFlow (Full)} & \textbf{3.23} & \textbf{5.76} & \textbf{0.55} \\
    \bottomrule
  \end{tabularx}
\end{table}

Table~\ref{tab:mechanism-ablation} dissects the mechanistic contribution of each architectural component on AV2 under 50\% mixed missingness (answering \textbf{Q3}), holding queries, masks, network capacity, and sample count strictly fixed.

\textbf{Complementary synergy of TMR and CFA.} Raw TMR retrieval achieves 6.41~m minADE and 1.41~m $\mathrm{minADE}_{\rm miss}$ because retrieved training exemplars capture global traffic topology yet exhibit local coordinate offsets against the query. Applying banded smooth alignment (Eq.~\eqref{eq:smooth-warp}) immediately removes boundary discontinuities, lowering minADE by 22.5\%, minFDE by 24.4\%, and $\mathrm{minADE}_{\rm miss}$ by 34.8\% (to 4.97~m, 8.79~m, and 0.92~m). Applying CFA on top of those aligned anchors yields an additional 35.0\% drop in minADE, 34.5\% in minFDE, and 40.2\% in $\mathrm{minADE}_{\rm miss}$. The two single-module ablations confirm why neither component suffices in isolation: \emph{CFA w/o TMR} stalls at 4.45~m minADE and 1.06~m $\mathrm{minADE}_{\rm miss}$ because transporting isotropic Gaussian noise across 50\% missingness loses global route anchoring, whereas \emph{TMR-CVAE} stalls at 4.02~m minADE and 0.88~m $\mathrm{minADE}_{\rm miss}$ because a one-shot variational decoder lacks iterative continuous trajectory transport. Disabling only the variational adapter inside CFA raises minADE from 3.23~m to 3.61~m (+11.8\%) and $\mathrm{minADE}_{\rm miss}$ from 0.55~m to 0.72~m (+30.9\%), verifying that pre-shaping the flow source around each mode relieves the velocity field of coarse local offsets.

\textbf{Internal TMR mechanics.} Removing the binary mask from the kinematic key $\Phi_{\mathrm{kin}}$ degrades minADE by +14.2\% (to 3.69~m) and $\mathrm{minADE}_{\rm miss}$ by +36.4\% (to 0.75~m). Without explicit mask channels, linearly interpolated paths from sparse tail masks and dense random masks collide in key space, pulling kinematically incompatible exemplars. Removing banded smooth alignment produces the largest single-component penalty across the entire table: minADE rises by +17.0\% (to 3.78~m) and $\mathrm{minADE}_{\rm miss}$ jumps by +43.6\% (to 0.79~m). Geometrically aligning retrieved paths before CFA is therefore essential so that the flow field operates on smooth, boundary-compatible manifolds rather than fighting discontinuous jumps at visible timestamps.

\textbf{Internal CFA mechanics.} Every internal mechanism of CFA exhibits a distinct, interpretable failure signature when ablated:
(i) \emph{Mode anchoring and staged adaptation:} Removing mode-reference conditioning ($\mathbf{R}_q$ in $\boldsymbol{\Gamma}_q$), prior-residual supervision ($\mathcal{L}_{\mathrm{prior}}$), staged optimization, or KL regularization ($\mathcal{L}_{\mathrm{KL}}$) increases minADE by +9.6\%, +9.0\%, +7.7\%, and +6.2\%, respectively (corresponding to 5.8\%--8.8\% error reductions contributed by each element), while inflating $\mathrm{minADE}_{\rm miss}$ by +16.4\% to +25.5\%. Mechanistically, retaining $\mathbf{R}_q$ inside the velocity context prevents trajectory samples from drifting toward an average mode, while staged optimization stabilizes the empirical transport map before adapting its source.
(ii) \emph{Destination coverage:} Removing endpoint-aware training coupling (Eq.~\eqref{eq:coupling-cost}) or inference diversity coverage (Eq.~\eqref{eq:anchor-allocation}) penalizes future forecasting heavily (+8.0\% and +9.9\% minADE, and +5.0\% and +6.4\% minFDE), while barely perturbing missing-history error (+5.5\% for diversity coverage). This asymmetry aligns directly with their mathematical role: endpoint coupling straightens long-horizon transport paths, and diversity allocation spreads the $S$ anchors across distinct destination branches instead of clustering duplicates.
(iii) \emph{Hard boundary preservation:} Removing observation projection ($\mathcal{P}_q$) produces the exact opposite signature, raising minADE by +5.0\% yet inflating $\mathrm{minADE}_{\rm miss}$ by +20.0\% (0.55~m to 0.66~m). Without hard projection after each Euler update, numerical discretization drift corrupts observed anchors and weakens interpolation constraints over adjacent missing frames.

\subsection{Robustness Across Missingness Regimes and Heterogeneous Agents}
\label{sec:robustness}

\begin{table}[!t]
  \centering
  \caption{AV2 Forecasting Robustness Across Missingness Patterns (50\%) and Missing Ratios (0\%--75\%). Best Values Are \textbf{Bold}, Second-Best Are \underline{Underlined}, and MemoFlow Is Highlighted.}
  \label{tab:mask-robustness}
  \scriptsize
  \setlength{\tabcolsep}{3.0pt}
  \renewcommand{\arraystretch}{1.05}

  \textbf{(a) Performance across mask patterns (50\% missingness)}\par\vspace{2pt}
  \begin{tabularx}{\columnwidth}{@{}lLCC@{}}
    \toprule
    \textbf{Mask Pattern} & \textbf{Method} & \textbf{minADE} & \textbf{minFDE} \\
    \midrule
    \multirow{3}{*}{Random points}
      & CFA w/o TMR & 4.10 & 7.10 \\
      & TMR-CVAE & \underline{3.75} & \underline{6.72} \\
      & \cellcolor{memoshade}\textbf{MemoFlow} & \cellcolor{memoshade}\textbf{2.98} & \cellcolor{memoshade}\textbf{5.38} \\
    \addlinespace[2pt]
    \multirow{3}{*}{Contiguous block}
      & CFA w/o TMR & 4.48 & 7.72 \\
      & TMR-CVAE & \underline{4.05} & \underline{7.28} \\
      & \cellcolor{memoshade}\textbf{MemoFlow} & \cellcolor{memoshade}\textbf{3.25} & \cellcolor{memoshade}\textbf{5.79} \\
    \addlinespace[2pt]
    \multirow{3}{*}{Recent tail}
      & CFA w/o TMR & 4.78 & 8.22 \\
      & TMR-CVAE & \underline{4.26} & \underline{7.76} \\
      & \cellcolor{memoshade}\textbf{MemoFlow} & \cellcolor{memoshade}\textbf{3.46} & \cellcolor{memoshade}\textbf{6.12} \\
    \bottomrule
  \end{tabularx}

  \vspace{5pt}
  \textbf{(b) minADE across missing ratios (mixed masks)}\par\vspace{2pt}
  \begin{tabularx}{\columnwidth}{@{}LCC>{\columncolor{memoshade}}C@{}}
    \toprule
    \textbf{Missing Ratio} & \textbf{MS-TIP} & \textbf{MoFlow} & \textbf{MemoFlow} \\
    \midrule
    0\% (Complete) & 3.10 & \underline{2.78} & \textbf{2.32} \\
    25\%           & 4.12 & \underline{3.45} & \textbf{2.71} \\
    50\%           & 6.12 & \underline{4.62} & \textbf{3.23} \\
    75\%           & 7.84 & \underline{6.52} & \textbf{4.68} \\
    \bottomrule
  \end{tabularx}

  \vspace{5pt}
  \textbf{(c) minFDE across missing ratios (mixed masks)}\par\vspace{2pt}
  \begin{tabularx}{\columnwidth}{@{}LCC>{\columncolor{memoshade}}C@{}}
    \toprule
    \textbf{Missing Ratio} & \textbf{MS-TIP} & \textbf{MoFlow} & \textbf{MemoFlow} \\
    \midrule
    0\% (Complete) & 5.62 & \underline{4.91} & \textbf{4.16} \\
    25\%           & 7.44 & \underline{6.12} & \textbf{4.83} \\
    50\%           & 11.58 & \underline{8.05} & \textbf{5.76} \\
    75\%           & 14.92 & \underline{11.36} & \textbf{8.14} \\
    \bottomrule
  \end{tabularx}
\end{table}

Table~\ref{tab:mask-robustness} and Table~\ref{tab:object-types} investigate \textbf{Q4} by stress-testing MemoFlow across qualitatively distinct occlusion geometries, extreme missingness levels up to 75\%, and heterogeneous traffic participants.

\textbf{Invariance across occlusion geometries and widening advantage under sparsity.} As shown in Table~\ref{tab:mask-robustness}(a), error rises monotonically across all predictors when moving from random frame drops to contiguous block occlusions and recent-tail losses. This physical progression reflects boundary information loss: random drops retain bracketing points that constrain velocity estimates, whereas recent-tail occlusions erase the instantaneous velocity and heading vectors closest to $t$ = $T_h$, amplifying kinematic extrapolation uncertainty. Despite this rising difficulty, MemoFlow maintains an almost uniform relative reduction over TMR-CVAE across all three regimes (20.5\%, 19.8\%, and 18.8\% lower minADE, alongside 19.9\%, 20.5\%, and 21.1\% lower minFDE), confirming that TMR--CFA exploits complete empirical motion structures rather than overfitting to a single interpolation geometry.

Table~\ref{tab:mask-robustness}(b)--(c) expose a deeper mechanistic property across missing ratios from 0\% to 75\%. Even with complete histories (0\% missingness), memory-anchored flow matching outperforms MoFlow by 16.5\% in minADE (2.32~m vs. 2.78~m) and 15.3\% in minFDE (4.16~m vs. 4.91~m), confirming that empirical motion anchors form a stronger generative prior than isotropic Gaussian noise even without missing data. As historical evidence grows sparse, MemoFlow's advantage widens sharply: relative minADE gains over MoFlow expand from 16.5\% (0\%) to 21.4\% (25\%), 30.1\% (50\%), and 28.2\% (75\%). Across the full 0\%$\to$75\% range, MemoFlow's minADE degrades by 101.7\% (and minFDE by 95.7\%), markedly flatter than MoFlow (+134.5\% minADE, +131.4\% minFDE) and MS-TIP (+152.9\% minADE, +165.5\% minFDE). When local observations collapse to as few as two points at 75\% missingness, purely parametric encoders lose kinematic observability, whereas TMR retrieves structurally coherent complete maneuvers that stabilize both imputation and forecasting.

\begin{table}[!t]
  \centering
  \caption{MemoFlow Breakdown by Focal-Agent Class on AV2 Under 50\% Mixed Missingness.}
  \label{tab:object-types}
  \scriptsize
  \setlength{\tabcolsep}{2.6pt}
  \renewcommand{\arraystretch}{1.04}
  \begin{tabularx}{\columnwidth}{@{}lRRRR@{}}
    \toprule
    \textbf{Agent Class} & \textbf{Queries} & \textbf{minADE} & \textbf{minFDE} & \textbf{minADE}\textsubscript{\textbf{miss}} \\
    \midrule
    Vehicle      & 1,452 & 3.40 & 6.07 & 0.57 \\
    Pedestrian   & 102   & 1.06 & 1.99 & 0.21 \\
    Bus          & 46    & 3.37 & 5.52 & 0.69 \\
    Cyclist      & 24    & 2.15 & 4.32 & 0.59 \\
    Motorcyclist & 15    & 2.57 & 4.64 & 0.44 \\
    \midrule
    \rowcolor{memoshade}
    \textbf{All Agents (Weighted)} & \textbf{1,639} & \textbf{3.23} & \textbf{5.76} & \textbf{0.55} \\
    \bottomrule
  \end{tabularx}
\end{table}

\textbf{Cross-kinematic generalization across heterogeneous road users.} Table~\ref{tab:object-types} stratifies the 1,639 AV2 evaluation queries by agent category. Vehicles account for 88.6\% of the evaluation cohort and anchor the aggregate metrics (3.40~m minADE, 0.57~m $\mathrm{minADE}_{\rm miss}$), while MemoFlow generalizes smoothly across markedly different speed envelopes without class-specific architectural tuning. Slow-moving pedestrians achieve 1.06~m minADE and 0.21~m $\mathrm{minADE}_{\rm miss}$, cyclists and motorcyclists fall cleanly into intermediate kinematic bands (2.15~m and 2.57~m minADE), and large buses achieve lower future minFDE than passenger cars (5.52~m vs. 6.07~m) due to constrained lane-following dynamics yet exhibit slightly higher $\mathrm{minADE}_{\rm miss}$ (0.69~m) owing to wider turning envelopes. This contrast highlights why decoupled imputation difficulty does not mirror forecasting difficulty, further reinforcing joint trajectory modeling across diverse traffic participants.

\subsection{Sensitivity Analysis and Computational Efficiency}
\label{sec:efficiency}

\begin{table}[!t]
  \centering
  \caption{Sensitivity of Memory Scale, Retrieval Width $K$, and Euler Steps on AV2 (50\% Missing History). Default Configuration Is Highlighted.}
  \label{tab:retrieval-sensitivity}
  \scriptsize
  \setlength{\tabcolsep}{2.2pt}
  \renewcommand{\arraystretch}{1.04}

  \textbf{(a) Retrieval scale (Pool Recall@2m over top-$K$ candidates)}\par\vspace{2pt}
  \begin{tabularx}{\columnwidth}{@{}llCCC@{}}
    \toprule
    \textbf{Factor} & \textbf{Setting} & \textbf{Rec.@2m (\%)} & \textbf{minADE} & \textbf{Time (ms)} \\
    \midrule
    \multirow{3}{*}{Memory size $N$}
      & 2,048 & 20.6 & 3.64 & \textbf{0.98} \\
      & 4,096 & \underline{24.7} & \underline{3.43} & \underline{1.04} \\
      & \cellcolor{memoshade}\textbf{8,192 (Def.)} & \cellcolor{memoshade}\textbf{28.4} & \cellcolor{memoshade}\textbf{3.23} & \cellcolor{memoshade}1.13 \\
    \addlinespace[2pt]
    \multirow{3}{*}{Retrieval width $K$}
      & 12 & 24.8 & 3.44 & \textbf{1.04} \\
      & \cellcolor{memoshade}\textbf{20 (Def.)} & \cellcolor{memoshade}\underline{28.4} & \cellcolor{memoshade}\underline{3.23} & \cellcolor{memoshade}\underline{1.13} \\
      & 40 & \textbf{30.1} & \textbf{3.22} & 1.35 \\
    \bottomrule
  \end{tabularx}

  \vspace{4pt}
  \textbf{(b) CFA numerical integration ($N = 8{,}192$, $K = 20$)}\par\vspace{2pt}
  \begin{tabularx}{\columnwidth}{@{}CCCC@{}}
    \toprule
    \textbf{Euler Steps $N_{\mathrm{step}}$} & \textbf{minADE} & \textbf{minFDE} & \textbf{Time (ms)} \\
    \midrule
    4  & 3.62 & 6.41 & \textbf{0.72} \\
    8  & 3.34 & 5.91 & \underline{0.91} \\
    \rowcolor{memoshade}
    \textbf{12 (Default)} & 3.23 & 5.76 & 1.13 \\
    16 & \underline{3.22} & \underline{5.74} & 1.34 \\
    24 & \textbf{3.21} & \textbf{5.73} & 1.78 \\
    \bottomrule
  \end{tabularx}
\end{table}

Table~\ref{tab:retrieval-sensitivity} and Table~\ref{tab:retrieval-efficiency} answer \textbf{Q5}, quantifying hyperparameter sensitivity and proving that MemoFlow's dual-module design incurs minimal computational overhead.

\textbf{Hyperparameter scaling and saturation knees.} Expanding the indexed memory bank $N$ from 2,048 to 8,192 trajectories (Table~\ref{tab:retrieval-sensitivity}(a)) enriches modal coverage, raising top-$K$ Pool Recall@2m by +7.8 percentage points (20.6\% to 28.4\%) and cutting minADE by 11.3\% (3.64~m to 3.23~m) for only +0.15~ms additional latency. By contrast, widening the candidate pool $K$ beyond 20 exhibits rapid saturation: doubling $K$ from 20 to 40 adds 1.7 recall points yet trims minADE by only 0.01~m while raising end-to-end latency by +19.5\% due to solving twice as many smooth-alignment systems. Numerical ODE integration displays an equally sharp knee (Table~\ref{tab:retrieval-sensitivity}(b)). Increasing Euler steps from $N_{\mathrm{step}}$ = 4 to 12 reduces minADE by 10.8\% and minFDE by 10.1\% because curved trajectory maneuvers require sufficient temporal resolution along the velocity field. Pushing further from 12 to 24 steps yields less than 0.65\% error reduction while inflating runtime by +57.5\% (1.13~ms to 1.78~ms). Straight-path optimal-transport coupling thus allows CFA to converge accurately in just 12 lightweight steps, justifying our default operating point ($N$ = $8{,}192$, $K$ = 20, $N_{\mathrm{step}}$ = 12).

\begin{table}[!t]
  \centering
  \caption{Retrieval Backend Profiling ($N = 8{,}192$, $K = 20$) and End-to-End Model Efficiency on AV2 (Batch Size 1, RTX~4090).}
  \label{tab:retrieval-efficiency}
  \scriptsize
  \setlength{\tabcolsep}{2.6pt}
  \renewcommand{\arraystretch}{1.04}

  \textbf{(a) Retrieval index backend trade-off}\par\vspace{2pt}
  \begin{tabularx}{\columnwidth}{@{}lRRR@{}}
    \toprule
    \textbf{Backend} & \textbf{Top-20 Agr. (\%)} & \textbf{Time (ms)} & \textbf{Index (MiB)} \\
    \midrule
    \rowcolor{memoshade}
    \textbf{Exact inner product} & \textbf{100.00} & 0.051 & \underline{2.25} \\
    IVF-Flat~\cite{johnson2021billion} & \textbf{100.00} & \underline{0.016} & 2.32 \\
    IVF-PQ~\cite{jegou2011product} & 48.76 & 0.018 & \textbf{1.42} \\
    HNSW~\cite{malkov2020efficient} & \underline{99.16} & \textbf{0.015} & 4.41 \\
    \bottomrule
  \end{tabularx}

  \vspace{4pt}
  \textbf{(b) End-to-end model footprint and latency}\par\vspace{2pt}
  \begin{tabularx}{\columnwidth}{@{}lCCC@{}}
    \toprule
    \textbf{Method} & \textbf{Params. (M)} & \textbf{GPU Mem. (GiB)} & \textbf{Latency (ms)} \\
    \midrule
    Transformer~\cite{vaswani2017attention} & \textbf{0.31} & \textbf{0.42} & \textbf{0.34} \\
    Trajectron++~\cite{salzmann2020trajectron} & 1.42 & 0.88 & 1.96 \\
    CFA w/o TMR & \underline{0.69} & 0.82 & 1.05 \\
    TMR-CVAE & 0.74 & \underline{0.71} & \underline{0.78} \\
    \rowcolor{memoshade}
    \textbf{MemoFlow (Ours)} & 0.92 & 1.08 & 1.13 \\
    \bottomrule
  \end{tabularx}
\end{table}

\textbf{Retrieval index choice and real-time Pareto dominance.} Table~\ref{tab:retrieval-efficiency}(a) benchmarks exact inner-product lookup against approximate nearest-neighbor (ANN) backends~\cite{jegou2011product,malkov2020efficient,johnson2021billion} on the 8,192-entry key bank. The exact search executes in just 0.051~ms, representing only \textbf{4.5\%} of MemoFlow's 1.13~ms total inference latency, while occupying 2.25~MiB of memory and preserving 100.00\% top-20 ranking fidelity. IVF-Flat and HNSW trim at most 0.036~ms from total runtime (negligible end-to-end), whereas IVF-PQ compresses index size by 36.9\% at the severe cost of losing over half of the exact candidate pool (48.76\% top-20 agreement). Exact GPU search is therefore strictly optimal at this memory scale, while HNSW or IVF-Flat provide seamless drop-in scaling should future city-scale deployments expand $N$ by orders of magnitude.

Finally, Table~\ref{tab:retrieval-efficiency}(b) refutes any concern that combining trajectory retrieval with conditional flow matching produces a heavy model. Complete MemoFlow uses only 0.92M parameters, 1.08~GiB peak GPU memory, and \textbf{1.13~ms} per query, delivering \textbf{885~Hz} real-time throughput that is nearly two orders of magnitude faster than a standard 10~Hz autonomous-driving perception cycle. Compared with Trajectron++, MemoFlow uses 35.2\% fewer parameters (0.92M vs. 1.42M) and runs 42.3\% faster (1.13~ms vs. 1.96~ms) while cutting AV2 minADE by more than half (3.23~m vs. 7.14~m). Adding the entire TMR module to CFA costs just +0.08~ms (1.05~ms to 1.13~ms) while eliminating 1.22~m of minADE and 0.51~m of missing-history reconstruction error, establishing MemoFlow firmly on the Pareto frontier of accuracy and speed.

\section{Conclusion and Future Work}
\label{sec:conclusion}

We introduced \textbf{MemoFlow}, a memory-anchored conditional flow matching framework that addresses the structural coupling between missing-history ambiguity and multimodal future uncertainty in trajectory forecasting with incomplete histories. By unifying non-parametric Trajectory Memory Retrieval (TMR) with observation-preserving Conditional Flow Adaptation (CFA), MemoFlow replaces unstructured Gaussian flow priors with smoothly aligned empirical motion modes and refines each hypothesis independently using hard boundary projection. This unified design eliminates both single-completion modal collapse and neighbor-averaging blur within a single lightweight transport process. Comprehensive experiments on Argoverse~2 and all five ETH/UCY scenes confirm decisive gains across vehicle and pedestrian trajectories, missingness patterns, missing ratios up to 75\%, and cross-conditioned history-future consistency, reducing AV2 minADE by 30.1\%, minFDE by 28.4\%, and missing-history error by 32.1\% relative to MoFlow while operating at 1.13~ms per query (885~Hz).

Two promising directions naturally extend this framework toward open-world deployment. First, while CFA adapts the speed, curvature, and endpoint geometry of retrieved maneuvers with high fidelity, continually updating the memory bank with streaming data~\cite{miao2025streaming,zhou2023querycentric} could allow deployed agents to absorb previously unseen intersection topologies and evolving urban traffic regimes online without offline retraining. Second, integrating multi-agent scene interaction graphs and high-definition map semantics into the retrieval key and velocity backbone offers a direct avenue to couple social collision avoidance with partial-observation resilience in dense multi-agent scenes.

\renewcommand{\IEEEbibitemsep}{0pt plus 0.3pt}
\bibliographystyle{IEEEtran}
\bibliography{main}

\makeatletter
\def\@IEEEBIOphotowidth{0.62in}
\def\@IEEEBIOphotodepth{0.78in}
\def\@IEEEBIOhangwidth{0.72in}
\def\@IEEEBIOhangdepth{0.78in}
\def\@IEEEBIOskipN{0.55\baselineskip}
\makeatother

\begin{IEEEbiography}[{\includegraphics[width=0.62in,height=0.78in,clip,keepaspectratio]{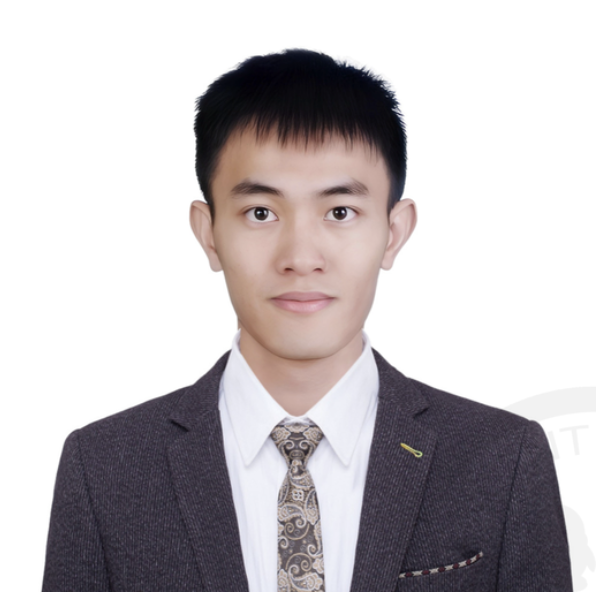}}]{Jiayang Wu}
received the B.S. degree in electronic information engineering from Guangdong Ocean University, Zhanjiang, China, in 2023, and the M.S. degree from Jinan University, Guangzhou, China, in 2026. He is currently pursuing the Ph.D. degree with the School of Engineering, Westlake University, Hangzhou, China. His research interests include data mining, artificial intelligence, and applications in biological design. He has published papers in international conferences and journals, including \textit{AAAI}, \textit{NeurIPS}, \textit{EAAI}, \textit{KBS}, \textit{TIST}, \textit{TALLIP}, \textit{TCSS}, and \textit{NN}.
\end{IEEEbiography}

\begin{IEEEbiography}[{\includegraphics[width=0.62in,height=0.78in,clip,keepaspectratio]{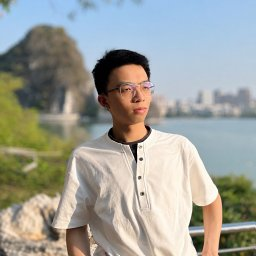}}]{Yonghao Wu}
received the B.S. degree in electronic information engineering from Guangdong Ocean University, Zhanjiang, China, in 2023 and the M.S. degree in electronic information engineering from South China Normal University, Guangzhou, China, in 2026. His research interests include data mining and trajectory prediction.
\end{IEEEbiography}

\begin{IEEEbiography}[{\includegraphics[width=0.62in,height=0.78in,clip,keepaspectratio]{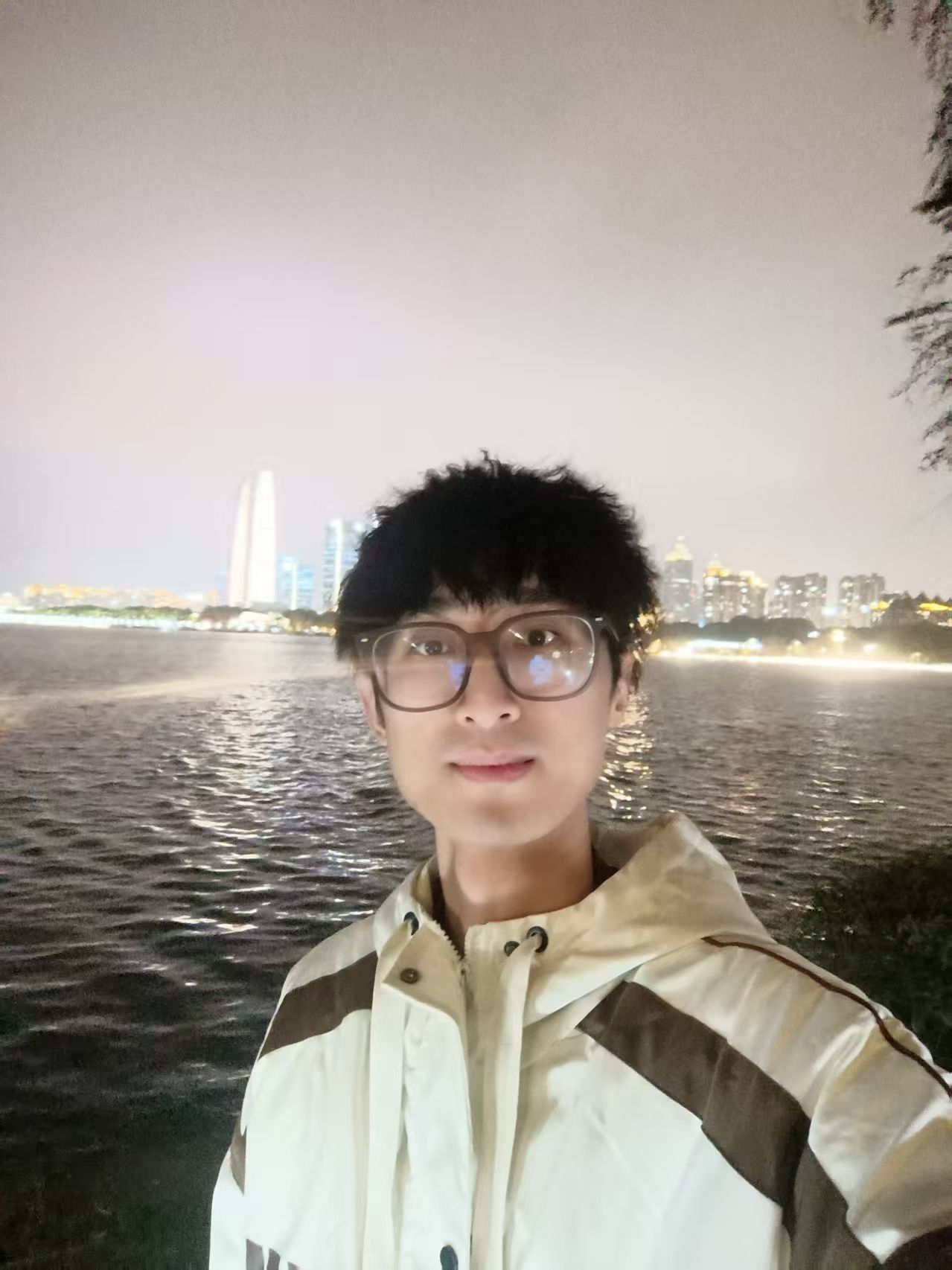}}]{Jiahao Zhang}
received the B.S. degree from Dongguan University of Technology, Dongguan, China, in 2023 and the M.S. degree from South China Normal University, Guangzhou, China, in 2026. His research interests include AI agents, personalized language models, agentic reinforcement learning, and data mining.
\end{IEEEbiography}

\begin{IEEEbiography}[{\includegraphics[width=0.62in,height=0.78in,clip,keepaspectratio]{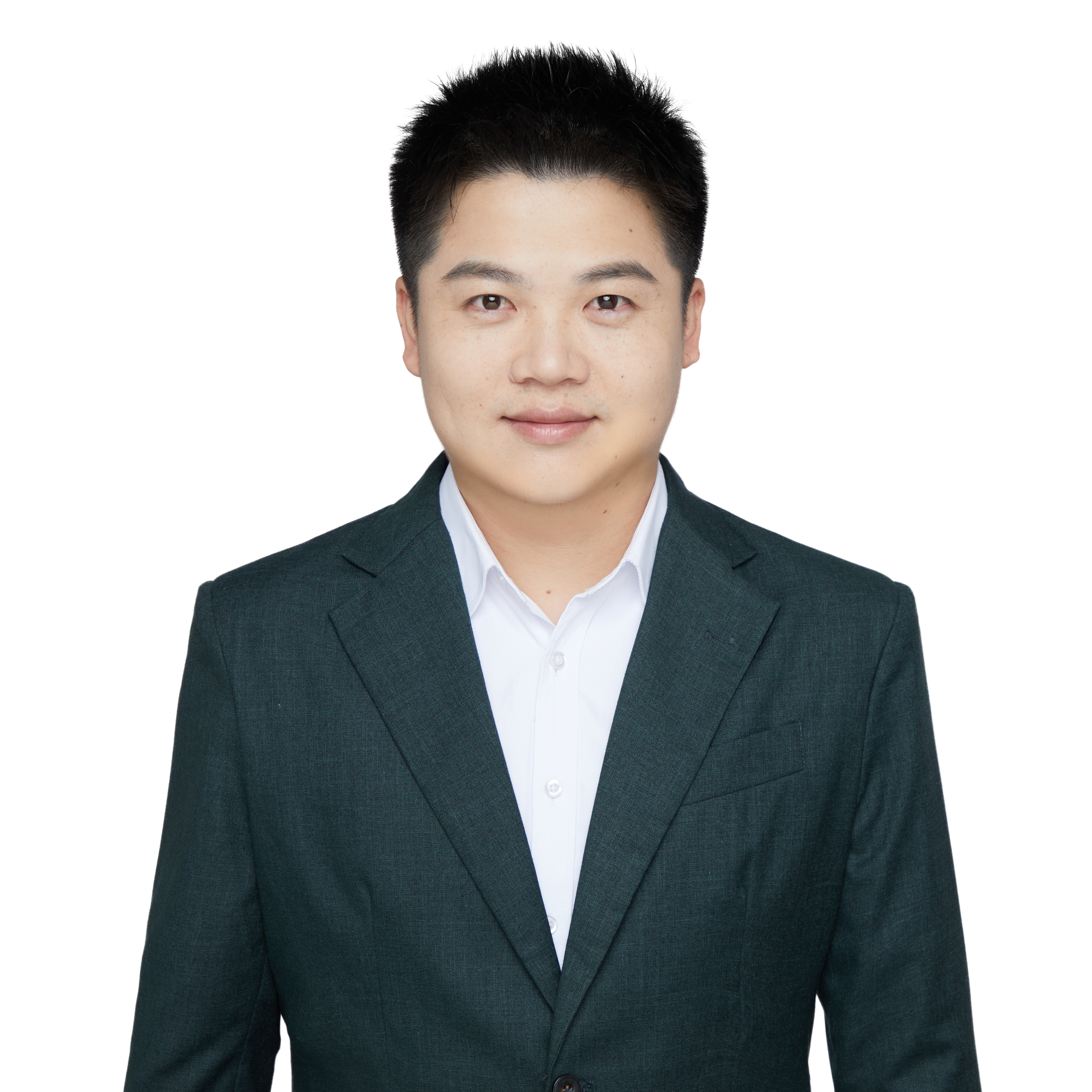}}]{Haitao Yuan}
is currently a Research Fellow working with Prof. Gao Cong at the College of Computing and Data Science, Nanyang Technological University, Singapore. He received the B.S. degree from Beihang University, Beijing, China, in 2016 and the Ph.D. degree in computer science from Tsinghua University, Beijing, China, in 2021 under the supervision of Prof. Guoliang Li and Prof. Ling Feng. His research focuses on database and machine-learning technologies for spatiotemporal and multimodal data in transportation, healthcare, and education.
\end{IEEEbiography}

\begin{IEEEbiography}[{\includegraphics[width=0.62in,height=0.78in,clip,keepaspectratio]{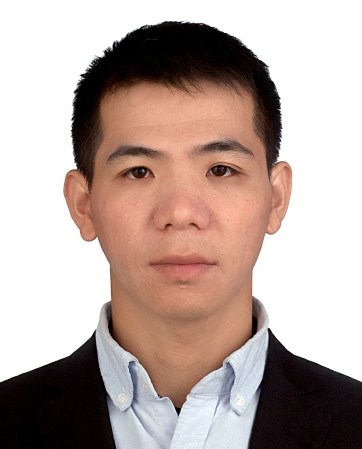}}]{Wensheng Gan}
(Member, IEEE) received the B.S. degree in computer science from South China Normal University, Guangzhou, China, in 2013 and the Ph.D. degree in computer science and technology from Harbin Institute of Technology (Shenzhen), Shenzhen, China, in 2019. He is currently an Associate Professor with the College of Cyber Security, Jinan University, Guangzhou, China. His research interests include data mining, artificial intelligence, and cybersecurity. He has published more than 250 research papers in peer-reviewed journals and international conferences.
\end{IEEEbiography}

\begin{IEEEbiography}[{\includegraphics[width=0.62in,height=0.78in,clip,keepaspectratio]{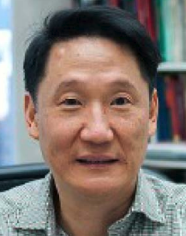}}]{Philip S. Yu}
(Life Fellow, IEEE) received the Ph.D. degree in electrical engineering from Stanford University, Stanford, CA, USA. He is a Distinguished Professor of computer science with the University of Illinois Chicago, Chicago, IL, USA, where he holds the Wexler Chair in Information Technology. Before joining academia, he worked at the IBM Thomas J. Watson Research Center. His research interests include data mining, artificial intelligence, and privacy. He has published more than 2500 research papers in peer-reviewed journals and international conferences. He received the ACM SIGKDD Innovation Award and the IEEE Computer Society Technical Achievement Award. He is a Fellow of the ACM.
\end{IEEEbiography}

\end{document}